\documentclass[10pt,twocolumn,letterpaper]{article}

\usepackage[pagenumbers]{cvpr} 

\usepackage{currfile}
\usepackage{caption}
\usepackage{graphicx}
\usepackage{amsmath,amssymb,mathtools}
\usepackage{booktabs,multirow,tabularx,array}
\usepackage[table]{xcolor}
\usepackage{xspace}
\usepackage{pifont}
\usepackage{bm}
\usepackage{microtype}

\definecolor{lviolet}{HTML}{6B4FBB}
\definecolor{lvioletd}{HTML}{4A2F96}
\definecolor{lvioletl}{HTML}{F1EDFB}
\definecolor{lblue}{HTML}{3C78B4}
\definecolor{lbluel}{HTML}{EEF4FA}
\definecolor{lamber}{HTML}{E5862B}
\definecolor{lgreen}{HTML}{2E9A6A}
\definecolor{lred}{HTML}{D0504F}
\definecolor{lgray}{HTML}{5B6270}
\definecolor{lhead}{HTML}{F3F4F6}

\newcommand{\secrow}[2]{\rowcolor{lbluel}\multicolumn{#1}{@{}l}{\textit{#2}}\\}
\newcommand{\oursrow}{\rowcolor{lvioletl}}
\newcommand{\headrow}{\rowcolor{lhead}}
\newcommand{\up}[1]{\,{\color{lviolet}\scriptsize$\uparrow$#1}}

\newcommand{\same}{\,{\color{lgray}\scriptsize$\pm$0.00}}
\newcommand{\best}[1]{\textbf{#1}}

\newcommand{\method}{LATCH-VLA\xspace}
\newcommand{\smv}{SimpleMemVLA\xspace}
\newcommand{\robomme}{RoboMME\xspace}

\newcommand{\cH}{\mathcal{H}}
\newcommand{\cO}{\mathcal{O}}
\newcommand{\cT}{\mathcal{T}}
\newcommand{\cL}{\mathcal{L}}

\renewcommand{\paragraph}[1]{\vspace{2pt}\noindent\textbf{#1}\enspace}

\definecolor{cvprblue}{rgb}{0.21,0.49,0.74}
\usepackage[pagebackref,breaklinks,colorlinks,allcolors=cvprblue]{hyperref}
\usepackage[capitalize,nameinlink]{cleveref}
\crefname{section}{Sec.}{Secs.}
\crefname{table}{Tab.}{Tabs.}
\crefname{figure}{Fig.}{Figs.}
\crefname{equation}{Eq.}{Eqs.}

\def\confName{CVPR}
\def\confYear{2027}

\title{LATCH-VLA: Binding Historical Events to Closed-Loop Robot Actions}

\author{Yi An$^{1}$ \quad Ziling Zhang$^{1}$ \quad WENG Pengfei$^{1}$\\
Yujia SUN$^{2}$ \quad Qing Gao$^{3}$ \quad Zhaojie Ju$^{1,*}$\\[3pt]
\small $^{1}$College of Biomedical Engineering and Instrument Science, Zhejiang University\\
\small $^{2}$Wuhan Zhidongli Robotics Co., Ltd., Wuhan, China\\
\small $^{3}$School of Electronics and Communication Engineering, Sun Yat-sen University, Shenzhen, China\\
\small $^{*}$Corresponding author: Zhaojie Ju \quad Yi An: \texttt{anyi@zju.edu.cn}}

\newcommand{\main}[1]{Sec.~\ref*{#1} of the main paper}
\newcommand{\maineq}[1]{Eq.~(\ref*{#1}) of the main paper}
\newcommand{\maintab}[1]{Tab.~\ref*{#1} of the main paper}
\newcommand{\mainfig}[1]{Fig.~\ref*{#1} of the main paper}
\begin{document}
\maketitle
\begin{figure*}[t]
\centering
\includegraphics[width=\linewidth]{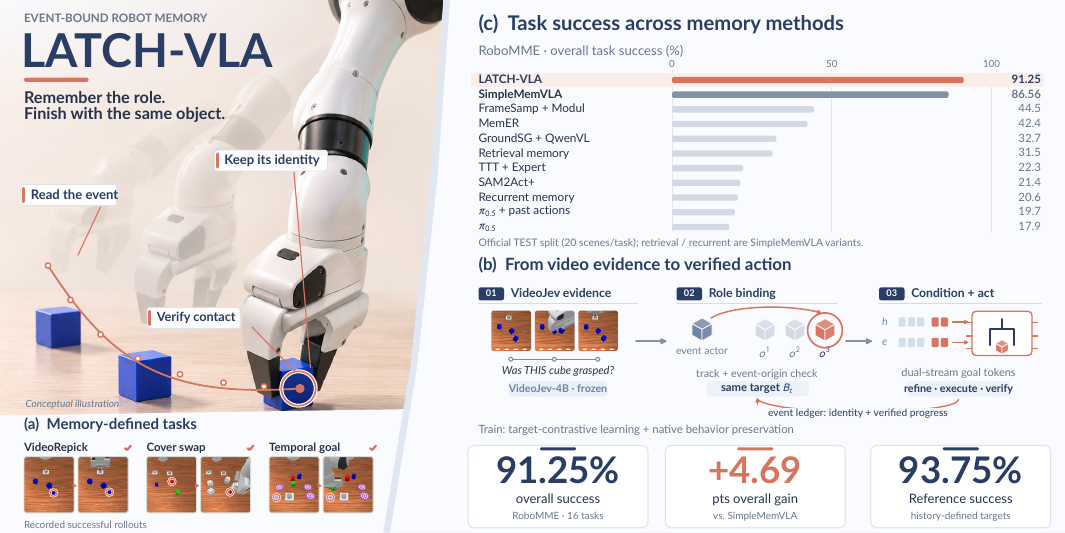}
\vspace{-2mm}
\captionsetup{hypcap=false}
\caption{\textbf{LATCH-VLA binds historical events to the objects the robot acts on.}
The conceptual illustration visualizes a persistent target through action.
\textbf{(a)}~Actual successful rollouts illustrate historical actor reference, cover identity through swaps, and a temporally specified placement goal.
\textbf{(b)}~Frozen VideoJev evaluates candidate-specific event evidence; event-origin checks and tracking bind the event role to a current object. Dual-stream goal tokens condition the action expert, while verified execution updates an object event ledger and closes the loop. Training contrasts alternative targets and preserves native behavior.
\textbf{(c)}~Overall \robomme success across memory methods on the shared TEST subset (20 scenes per task); \method improves over the previous state-of-the-art \smv by 4.69 percentage points. The conceptual robot artwork is AI-generated; rollout crops and numerical results come from recorded experiments.}
\captionsetup{hypcap=true}
\label{fig:teaser}
\end{figure*}

\begin{abstract}
Memory-dependent manipulation requires both identifying what happened in a video and using that event to constrain subsequent actions. A video-memory policy may overlook the decisive interaction or act on the wrong object after recognizing it. We introduce \method, a closed-loop vision-language-action framework that connects structured historical evidence to object-specific action conditions. A frozen VideoJev model scores event hypotheses, while visual tracking and event-origin checks ground the evidence in current object identities. Dual-stream goal tokens and target-contrastive learning make action predictions sensitive to the selected target. Execution evidence updates an object ledger, and geometric refinement supports identity-consistent contact and release. On the official \robomme TEST split, with 20 scenes in each of the 16 tasks, \method achieves 91.25\% overall success, improving over \smv (86.56\%) by 4.69 percentage points, led by a 13.75-point gain in Reference alongside improvements in Imitation and Object Permanence. Controlled ablations on affected scenes confirm the complementary roles of historical event planning ($-6.88$~pp), dual-stream goal conditioning, and closed-loop execution verification ($-45.00$~pp on repeated manipulation).
Code is available at {\def\UrlBreaks{\do\/}\def\UrlBigBreaks{}\url{https://github.com/chelseaalex/LATCH-VLA}}.
\end{abstract}

\section{Introduction}
\label{sec:intro}

A robot asked to pick the block that was highlighted earlier may now see several identical blocks and no highlight. The target is defined by \emph{what happened to it}, and the robot must act on that same object even if it has moved or been occluded. \robomme makes these demands explicit across counting, object permanence, historical reference, and imitation tasks~\cite{robomme2026}. Generalist vision-language-action (VLA) models provide capable language-conditioned control~\cite{rt22023,openvla2024,pi02024,pi052025}, while memory-augmented VLAs extend the observations available for decisions~\cite{memoryvla2026,mem2026,simplememvla2026}. For example, \smv feeds timestamped video to the backbone and passes representations of a generated subtask to a flow-matching action expert~\cite{simplememvla2026}.

Feeding a task instruction and video to a VLA leaves two distinct problems. The first is \emph{event interpretation}: the policy must identify which instance participated in an interaction, distinguish it from incidental motion, and find that instance again in the current scene. The second is \emph{action grounding}: the identified event must constrain which object the robot approaches, grasps, and releases. In VideoRepick, for example, the policy must first identify which of three identical cubes was grasped in the demonstration. It must then keep picking that cube and count a repetition only after a successful grasp and release. A plausible \emph{place the cube} subtask establishes neither the target identity nor whether a grasp actually occurred. Fine-grained re-identification errors in \smv~\cite{simplememvla2026} and the large performance gap across RoboMME Reference policies~\cite{robomme2026} motivate addressing both problems explicitly.

We introduce \method, which binds a historical event to a current object and carries that identity through closed-loop execution (\cref{fig:teaser,fig:overview}). The key observation is that a manipulation instruction usually specifies the historical distinction that matters. A robot can therefore query a finite set of object hypotheses, such as which candidates were highlighted, when a placement occurred, or which object was released on a given pad. VideoJev~\cite{videojev2026} directly scores answer choices and temporal intervals with a prediction head, avoiding autoregressive answer decoding. The scores support event verification, candidate comparison, and temporal ordering through the same video interface. \method tests the resulting evidence against object tracks and physical event cues, so the action policy receives a target in the current scene.

Once a target is bound, it conditions both streams of the VLA action expert. Holding the observations fixed while contrasting the correct goal with a real alternative teaches the expert to change its motion when the bound object changes. For repeated manipulation, the same identity constrains contact and release, and an event ledger updates progress from executed behavior. This shared interface connects video evidence to action prediction and feedback. A behavior-preservation objective and the native execution path maintain the reference policy's skills when no additional object constraint is active.

Across the 16 \robomme tasks, \method reaches 91.25\% success on a shared subset of the official TEST split (20 scenes per task), improving over the state-of-the-art \smv baseline (86.56\%) by 4.69 percentage points, with the largest gain (+13.75 points) in Reference tasks where the current target is defined by a past event. Our main contributions are threefold:
\begin{itemize}[leftmargin=*,itemsep=2pt,topsep=3pt]
\item \textbf{Object-grounded historical evidence.} Candidate-centered VideoJev queries and event-origin verification connect historical judgments to current object identities. The same interface supports single-target verification, variable-cardinality multi-object selection, and temporal reference.
\item \textbf{A persistent object target from evidence to execution.} Dual-stream goal tokens and target-contrastive learning make action predictions sensitive to the selected object. Object-constrained refinement and a contact-verified event ledger support identity-consistent execution during repeated manipulation and tie progress to observed grasp and release.
\item \textbf{Aggregate gains with mechanism controls.} The complete event system improves overall success by 4.69 percentage points across 16 tasks with zero per-task regressions. Matched component removals and evidence-level studies examine the contributions of historical plans, object conditioning, identity tracking, and execution feedback.
\end{itemize}

\edef\latchRelatedParskip{\the\parskip}
\setlength{\parskip}{0pt}
\section{Related Work}
\label{sec:related}

\paragraph{Vision-language-action policies.}
Large-scale robot transformers and VLAs map images and language to actions~\cite{rt12023,rt22023,octo2024,openvla2024}.
Diffusion and flow-matching action heads improve multimodal, high-frequency control~\cite{diffusionpolicy2023,pi02024,flowmatching2022}, and $\pi_{0.5}$ connects web knowledge, semantic subtask prediction, and low-level actions through heterogeneous co-training~\cite{pi052025}.
Intermediate reasoning such as embodied chain-of-thought or visual subgoals can further structure the mapping from language to action~\cite{ecot2024,cotvla2025}.
These approaches establish strong action generation and intermediate reasoning. Historical reference further requires grounding a past event in the current scene and preserving that referent during execution.

\paragraph{Memory for robot control.}
History-dependent manipulation requires information beyond the current frame.
Generic sequence memories, such as recurrent memory tokens~\cite{rmt2022} and test-time-trained fast weights~\cite{ttt2024}, as well as token dropping and frame sampling, have been adapted to VLAs in \robomme~\cite{robomme2026}.
MemoryVLA consolidates perceptual and cognitive representations in a memory bank~\cite{memoryvla2026}, and MEM combines compressed short-horizon video with long-horizon text~\cite{mem2026}.
MemER retrieves relevant keyframes to instruct a low-level policy~\cite{memer2025}, and SAM2Act+ adds a spatial memory bank with memory attention~\cite{sam2act2025}.
\smv uses timestamped native video as memory and conditions its action head on generated subtask hidden states~\cite{simplememvla2026}.
These works establish ways to represent and retrieve history for control. \method takes timestamped video memory as its starting point and links selected event evidence to an explicit identity used in both action prediction and progress updates.

\paragraph{Event reference, object permanence, and tracking.}
Reasoning about objects that are hidden or moved is a long-standing problem in video understanding, from containment in CATER~\cite{cater2020} to tracking through occluders~\cite{vanhoorick2023} and memory-based video object segmentation~\cite{xmem2022,sam22025}.
BeyondSCe addresses closely related event-referential grasping, where past interactions identify the grasp target and event priors guide active viewpoints under occlusion~\cite{beyondsce2026}.
VideoJev scores temporal intervals and textual alternatives without autoregressive answer decoding, while reusing video-prefix computation across queries~\cite{videojev2026}. Its authors report $2.8$--$3.1\times$ faster inference than their backbones on temporal grounding benchmarks. Direct scores let us express robot-relevant evidence as candidate judgments without generating an answer sequence to encode for downstream guidance. \method grounds these judgments in current object tracks, encodes them as action conditions, and maintains object identity through contact, release, and verified progress.

\paragraph{Supervised policy learning.}
Distillation transfers teacher behavior to a student, and learning without forgetting constrains changes in previously learned predictions~\cite{hinton2015,lwf2017}.
Interactive imitation provides corrective supervision on states visited by the policy~\cite{dagger2011}.
These objectives complement explicit object and event supervision.
\par
\setlength{\parskip}{\latchRelatedParskip}

\edef\latchMethodParskip{\the\parskip}
\setlength{\parskip}{0pt}
\makeatletter
\let\latchSavedCvprSection\cvprsection
\def\cvprsection{\@startsection{section}{1}{\z@}{-10pt}{7pt}{\large\bf}}
\makeatother
\section{Method}
\label{sec:method}
\let\cvprsection\latchSavedCvprSection
\begin{figure*}[t]
  \centering
  \includegraphics[width=\linewidth]{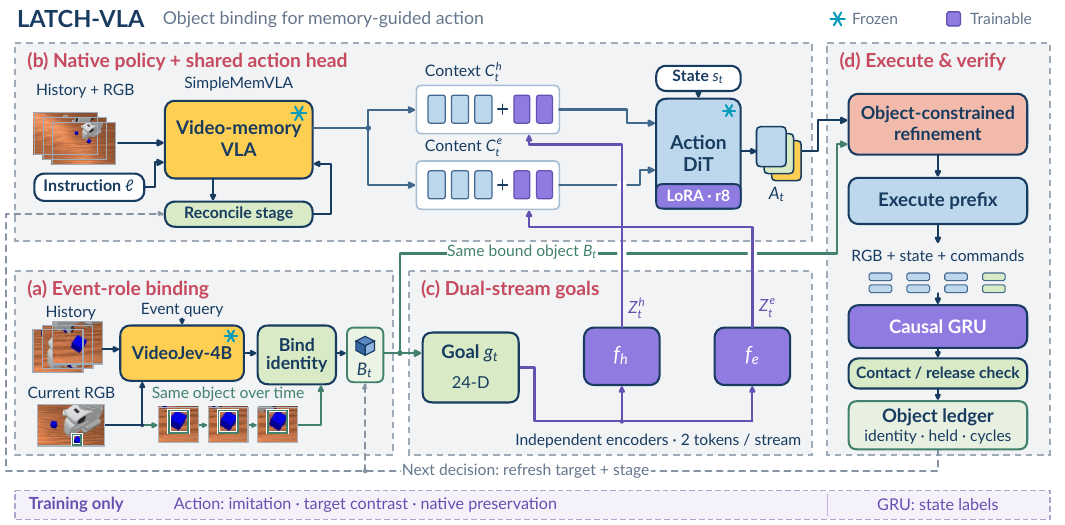}
  \vspace{-2mm}
  \caption{\textbf{From bound roles to executable interfaces.}
  \textbf{(a)}~Candidate-specific VideoJev evidence, RGB tracks and event checks bind a current object $B_t$.
  \textbf{(b,c)}~Independent encoders append two goal tokens to each native stream of the frozen VLA; both condition one LoRA-adapted action DiT.
  \textbf{(d)}~$B_t$ also constrains refinement. Verified execution updates the ledger, which refreshes the target and reconciles the stage before both streams are recomputed at the next decision. Snowflakes mark frozen weights; purple marks trained additions. Expanding \cref{fig:teaser}, task-specific component routes follow the supplement.}
  \label{fig:overview}
  \vspace{-3.5mm}
\end{figure*}

\paragraph{Problem setup.}
At time $t$ the robot receives an instruction $\ell$, a visual history $\cH_t$, current front and wrist images $(I^f_t,I^w_t)$, and proprioception $s_t$.
The base VLA produces a language stage and native conditions $C_t=(C^h_t,C^e_t)$, comprising a contextual stream and a token-content stream.
The action expert predicts a chunk of joint and gripper commands. The robot executes a prefix and then observes the scene again.
\method uses one object identity across three decisions: which current object satisfies the historical reference, how to act on it, and whether the intended operation has occurred.
At test time, online binding and refinement rely solely on RGB history, wrist observations, proprioception, and fixed robot kinematics; expert target annotations and simulator states are used only during offline training and camera-plane calibration (detailed in the supplement).

\par
\setlength{\parskip}{\latchMethodParskip}

\subsection{Binding Historical Evidence to Current Objects}
\label{sec:binding}

\paragraph{Query the past from the present.}
An instruction such as \emph{pick the cubes that were highlighted} specifies an event predicate over objects currently available to the robot.
We extract current candidates $\cO_t=\{o^i_t\}$ and associate each with a history track $\cT^i_t$.
Trajectory-aligned crops follow the candidate over time, and the full scene provides context for relational events.
This construction ties every video score to an object that the policy can act on.

\paragraph{Read candidate evidence.}
VideoJev-4B~\cite{videojev2026} directly scores textual alternatives and temporal intervals. For candidate $i$, we query both answer orders, map their outputs to the same semantic labels $c$, and average the aligned probabilities:
\begin{equation}
 \bar p_i(c)=\tfrac12[p_i^{\rightarrow}(c)+p_i^{\leftarrow}(c)].
 \label{eq:jev-order}
\end{equation}
For instance, in PickHighlight, the semantic label set is $\{\mathrm{Yes}, \mathrm{No}, \mathrm{Unknown}\}$. Candidates satisfying $\arg\max_c\bar p_i(c)=\mathrm{Yes}$ form the eligible target set $\mathcal{T}$ (with cardinality inferred from the history) and are ranked by $\bar p_i(\mathrm{Yes})$; at execution, stage color, visibility, and completion state determine the next target. For cover tasks, the same probability alignment is applied across five color alternatives, and the highest-scoring candidate is accepted when its decoded answer matches the requested color.

\paragraph{Resolve identities and temporal relations.}
Physical evidence identifies which object generated the event. For repeated grasping, lift onset, stable landing, and trajectory continuity narrow the semantic result when they identify a unique object supported by a Yes answer. Ambiguous physical evidence leaves the semantic judgment available. For covers, color observed before occlusion is propagated through later exchanges. For placement, release time, button time, pad identity, and visible occupancy jointly resolve the requested relation. Each rule produces a current target $B_t$ or a set of eligible identities. One-to-one RGB association maintains candidate identity through temporary occlusions. We use visible cube and cover detections for goal encoding, while a tracked pad can use its last observed location. If an eligible goal is unavailable, the action interface omits goal tokens. The supplement details association gates and recovery behavior.

\subsection{Dual-Stream Goal Conditioning}
\label{sec:conditioning}

The historical event explains \emph{why} an object is selected, and the object's current state determines \emph{where} to act.
Once event scores accept a target $B_t$ upstream, we encode its normalized image geometry, object category, gripper context, and rule-based validity indicators as $g_t=\Phi(B_t,\cO_t,s_t)\in\mathbb{R}^{24}$.
Two lightweight encoders inject the same binding into both conditioning streams of the action expert:
\begin{equation}
\begin{aligned}
 Z^h_t=f_h(g_t),\quad &Z^e_t=f_e(g_t),\qquad Z^h_t,Z^e_t\in\mathbb{R}^{2\times d},\\
 \widetilde C^h_t=[C^h_t;Z^h_t],\quad &\widetilde C^e_t=[C^e_t;Z^e_t].
\end{aligned}
\label{eq:tokens}
\end{equation}
The two encoders have independent weights and output tokens of width $d=2560$, matching the VLM conditioning width before projection into the 2048-width action DiT. The content encoder's output layer is zero-initialized.
We train the added rank-8 action parameters~\cite{lora2021}, both goal encoders, and the causal event estimator from scratch on TRAIN data.
The pretrained VLA representation, VideoJev judge, and base action weights remain frozen.
A complete dual-stream action module contains 7.35M trainable parameters. Expert grounded-subtask pixels identify the matching RGB candidate during training.

\paragraph{Goal construction and supervision.}
The 24-dimensional goal groups image-plane box and center coordinates, log-scaled region area, cube/cover/pad category, gripper width, neighboring-object separation, and binding-validity indicators. Coordinates are normalized from the $256\times256$ RGB image. Candidate geometry comes from RGB regions, while expert grounded-subtask pixels associate an unambiguous candidate with the demonstrated action during training. The validity indicators record whether a candidate passes the acceptance and identity-association checks used by the binding interface. The full encoding is specified in the supplement.

\paragraph{Target-contrastive, preservation-aware learning.}
An action loss alone need not depend on the selected object, so we intervene on the goal.
For an expert chunk $A^\star$, noise $\epsilon\sim\mathcal N(0,I)$, and flow time $\sigma\in[0,1]$, let $A_\sigma=(1-\sigma)A^\star+\sigma\epsilon$ and $v^\star=\epsilon-A^\star$~\cite{flowmatching2022,rectifiedflow2023}.
We write $e_\theta(g)=\|v_\theta(A_\sigma,\sigma;C_t,g,s_t)-v^\star\|_{M,w}^2$, where $M$ masks missing actions and $w$ emphasizes the executed prefix.
With the correct goal $g^+$ and a real alternative candidate $g^-$, we optimize
\begin{equation}
\begin{aligned}
 \cL_{\rm BC}&=\mathbb E\,[e_\theta(g^+)],\\
 \cL_{\rm rank}&=\mathbb E\big[\big(\delta+e_\theta(g^+)-e_\theta(g^-)\big)_+\big],\\
 \cL_{\rm keep}&=\mathbb E\big[\|v_\theta(A_\sigma,\sigma;C_t,s_t)-v_0(A_\sigma,\sigma;C_t,s_t)\|_{M,w}^2\big],\\
 \cL&=\cL_{\rm BC}+\lambda_r\cL_{\rm rank}+\lambda_p\cL_{\rm keep}.
\end{aligned}
\label{eq:learning}
\end{equation}
When ranking supervision is enabled, the term is applied when an alternative candidate exists and $\sigma\geq0.5$, focusing contrastive pressure on high-noise flow states where action predictions rely strongly on goal conditioning.
It changes only the goal, while observations, language, expert action, and sampled noise are shared, encouraging the correct goal to explain the demonstrated motion better than the alternative.
$\cL_{\rm keep}$ matches the trained module to the frozen reference $v_0$ from released \smv on native inputs without goal tokens~\cite{lwf2017}.
Training combines expert trajectories with expert corrections collected from real policy errors in TRAIN worlds~\cite{dagger2011}, with sampling balanced over tasks, worlds, and phases.
Action checkpoints and loss weights are selected on held-out TRAIN worlds that are physically disjoint from the training worlds.
At inference, flow integration maps noise at $\sigma=1$ to actions at $\sigma=0$.

\subsection{Execution-Grounded Event Memory}
\label{sec:ledger}

\begin{figure*}[t]
  \centering
  \includegraphics[width=\linewidth]{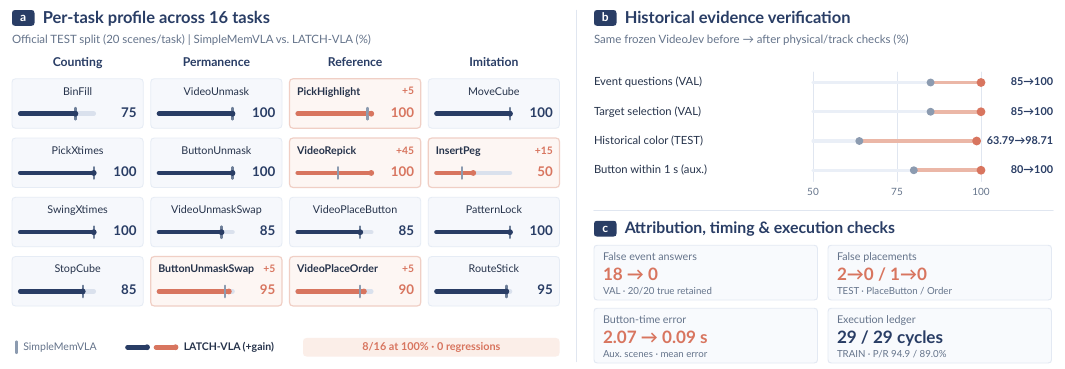}
  \vspace{-2mm}
  \caption{\textbf{Per-task performance and historical evidence verification.}
  \textbf{(a)}~Success rates (\%) comparing \smv and \method across all 16 \robomme tasks on the shared TEST subset (20 scenes per task).
  \textbf{(b)}~Evidence accuracy before and after physical and track verification using the same frozen VideoJev judge across VAL, TEST, and auxiliary timing cohorts.
  \textbf{(c)}~False event and placement counts, mean button-time error, and held-out TRAIN ledger checks (P/R denotes held-state precision/recall).}
  \label{fig:results}
  \vspace{-3.5mm}
\end{figure*}

Historical evidence selects the object. Execution feedback determines which operations on that object have occurred.
We maintain an object-level ledger $m_t$ that stores the active identity, the holding state, completed cycles, and recent contact evidence.
A causal GRU estimates table, held, or other states from a window of 32 RGB and proprioceptive feature samples, updated every two environment steps. TRAIN grasp states and object heights provide the labels.

Contact verification ties the predicted state to the bound object.
Estimated target-local contact, a sustained non-empty gripper width, and kinematic lift together support \emph{holding}, and a verified placement and release closes the cycle.
The ledger advances only after a complete, identity-consistent grasp-release event:
\begin{equation}
\begin{aligned}
 m_{t+q}&=U\big(m_t,\cO_{t+q},I^w_{t+q},s_{t+q},A^{\rm exec}_t\big),\\
 n^i_{t+q}&=n^i_t+\mathbf 1\big[\text{verified complete cycle on object } i\big],
\end{aligned}
\label{eq:ledger}
\end{equation}
where $q$ is the executed prefix length and $n^i$ counts completed cycles on object $i$.
Release clears the contact evidence of the previous cycle.
The ledger then reconciles the native language stage with the instruction: an unheld target with repetitions remaining is picked again, a held target is placed, and the terminal stage is permitted only once the count is reached.
A rewritten stage replaces the original text in the token sequence before the usual backbone forward pass. Both $C_t^h$ and $C_t^e$ are recomputed from that sequence, followed by goal-token injection. This uses the existing action-conditioning pass with no second autoregressive stage generation. The ledger preserves its identity record through temporary occlusion.
\Cref{fig:teaser}(b) summarizes how the bound identity and execution-grounded progress are shared across the evidence-to-action loop.

\subsection{Object-Constrained Closed-Loop Refinement}
\label{sec:refinement}

The binding also provides a spatial condition for executing a proposed chunk.
When refinement is enabled, the proposed prefix is checked before execution for target-inconsistent low-height closure or lift, and for premature release.
When refinement is required, the current RGB target and calibrated geometry guide a bounded approach, descent, closure, and lift.
The target is refreshed during approach and anchored during contact, which prevents the projected target from drifting as the object rises.
After an empty grasp, the robot first restores visibility and then reacquires the target.
Overall execution follows
\begin{equation}
 A^{\rm exec}_t=\Gamma\!\left(\pi_{\theta}\big(\widetilde C_t,s_t\big),\,B_t,\,m_t,\,s_t\right),
\label{eq:execution}
\end{equation}
where $\widetilde C_t=(\widetilde C^h_t,\widetilde C^e_t)$ denotes the dual-stream action conditions and $\Gamma$ returns the executed prefix, applying bounded refinement when triggered. Short feedback intervals let the controller reassess the target after each correction. Insufficient lift, gripper-width, or local contact evidence blocks a holding update and can trigger correction. When no eligible goal is bound, execution falls back to the frozen native head with the current stage text.

\paragraph{Feedback intervals and calibrated correction.}
Ordinary execution uses 16-step prefixes, whereas active geometric correction re-observes after every four commands, with a total bound of 160 steps and at most two retries after an empty grasp. A fixed pixel-to-table mapping, tool offset, and plane height are calibrated using TRAIN object positions and grasp states. At execution, this calibration and joint forward kinematics relate the RGB target to the robot tool. Release is checked against placement evidence and three consecutive gripper-opening observations before the previous cycle's contact state is cleared. Short feedback intervals therefore concentrate on correction, while the native action expert retains its ordinary execution interval elsewhere.

\section{Experiments}
\label{sec:experiments}

We evaluate whether explicit video judgments improve a VLA that already sees the episode history, which components turn those judgments into successful actions, and how accurately the system binds events to objects.

The evaluation follows the evidence-to-action pipeline. Aggregate task success tests whether explicit historical binding improves complete manipulation over a policy with native video memory. Matched component removals then examine how historical plans, object conditioning, identity tracking, and execution feedback contribute to these gains. Evidence-level measurements separately test event attribution and target selection, so improvements in video judgments can be distinguished from improvements in action execution. Qualitative rollouts connect these measurements to the behavior of the closed-loop system.

\subsection{Setup}
\label{sec:setup}

\paragraph{Benchmark and protocol.}
\robomme~\cite{robomme2026} groups 16 manipulation tasks into Counting, Object Permanence, Reference, and Imitation. For each task, we select the first 20 scenes from the official TEST split in index order (indices 0--19), yielding a fixed 320-scene evaluation subset shared by all compared methods~\cite{robomme2026,simplememvla2026}. TEST is held out from development and regression checks, and we use the official environment outcome as the success criterion. Training and model selection use physically disjoint TRAIN worlds, while the VideoRepick evidence study in \cref{fig:results}b--c uses 20 official VAL scenes.

\paragraph{Systems.}
We evaluate \method and released \smv across all 16 tasks (320 TEST scenes) using identical raw observation streams. The added action, goal, and event parameters are trained from scratch on TRAIN. Task-level checkpoint configurations, calibration details, and evaluator initialization are provided in the supplement.

\begin{samepage}
\paragraph{Implementation and training.}
The backbone receives front-view history sampled at 2\,fps over at most 60\,s, the current wrist image, and eight-dimensional proprioception. The Panda controller runs at 20\,Hz; the action expert predicts 30 joint-and-gripper commands with ten flow-sampling steps. The eight-task data collection contains 7,680 training and 384 selection examples from 160 and 32 disjoint TRAIN worlds, respectively. VideoRepick additionally includes 192 expert-takeover examples from early-termination states, with takeover observations preceding their aligned commands. AdamW uses an effective batch of 512, an action learning rate of $10^{-5}$, and a goal-encoder rate of $2\times10^{-4}$ ($10^{-4}$ for integrated VideoRepick). Checkpoints are selected by task on the held-out TRAIN worlds; candidates and stages within a task configuration share the same action checkpoint.\par
\end{samepage}

\begin{table}[!tb]
\centering
\small
\setlength{\tabcolsep}{3.0pt}
\caption{\textbf{Success rate (\%) on \robomme.}
All methods use the same first 20 scenes per task from the official TEST split (indices 0--19).
Baseline implementations follow~\cite{simplememvla2026} ($^\star$memory variants studied therein); all scores are evaluated on this shared 320-scene subset.
The last row shows \method minus \smv.}
\label{tab:main}
\vspace{-2mm}
\begin{tabular}{@{}lccccc@{}}
\toprule
\headrow
Method & Count. & Perm. & Ref. & Imit. & Avg.\\
\midrule
$\pi_{0.5}$~\cite{pi052025} & 28.8 & 17.0 & 17.2 & 8.8 & 17.9\\
$\pi_{0.5}$ + past actions & 29.1 & 22.8 & 15.9 & 11.2 & 19.7\\
GroundSG + QwenVL & 38.0 & 39.3 & 31.6 & 21.9 & 32.7\\
FrameSamp + Modul & 65.2 & 25.1 & 36.3 & 51.4 & 44.5\\
TTT + Expert~\cite{ttt2024} & 36.0 & 22.9 & 19.7 & 10.8 & 22.3\\
SAM2Act+~\cite{sam2act2025} & 35.3 & 26.0 & 16.8 & 7.3 & 21.4\\
MemER~\cite{memer2025} & 48.8 & 53.2 & 38.0 & 29.5 & 42.4\\
Retrieval memory$^\star$ & 46.5 & 42.0 & 13.5 & 24.0 & 31.5\\
Recurrent memory$^\star$ & 31.0 & 24.0 & 17.5 & 10.0 & 20.6\\
\smv~\cite{simplememvla2026} & \best{90.0} & 93.8 & 80.00 & 82.50 & 86.6\\
\oursrow
\method & \best{90.00} & \best{95.0} & \best{93.8} & \best{86.3} & \best{91.3}\\
\oursrow
\multicolumn{1}{@{}l}{\footnotesize\color{lviolet}$\Delta$} & \same & \up{1.3} & \up{13.8} & \up{3.8} & \up{4.7}\\
\bottomrule
\end{tabular}
\vspace{-3mm}
\end{table}

\begin{figure*}[t]
  \centering
  \includegraphics[width=\linewidth]{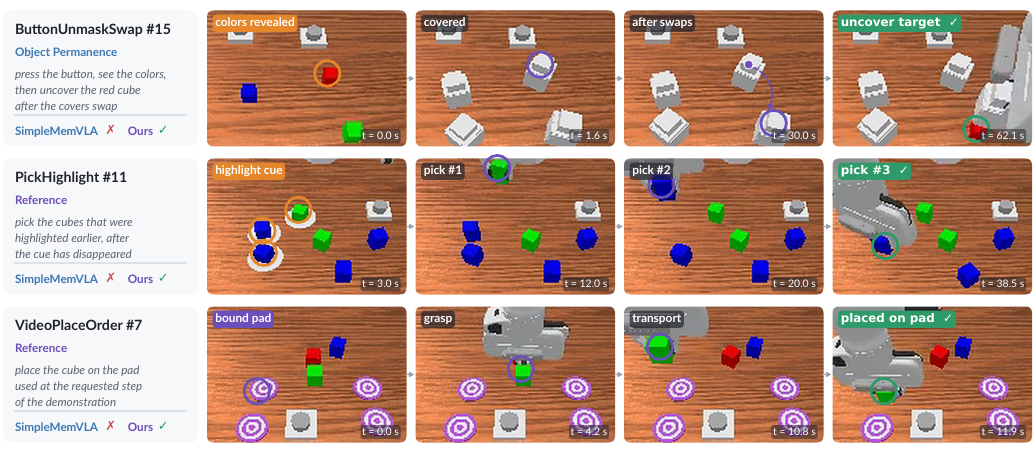}
  \vspace{-5mm}
  \caption{\textbf{Rescued scenes} in which the native policy fails and \method succeeds (frames from our recorded rollouts, front camera). Overlays mark the bound object and the evidence the binding is based on. Time stamps are in seconds of the episode.}
  \label{fig:qual}
  \vspace{-3.5mm}
\end{figure*}

\subsection{Task Success}
\label{sec:main}

Across all 16 tasks, \method achieves 91.25\% (292/320) success, improving over \smv at 86.56\% (277/320) by 4.69 percentage points (\cref{tab:main}). The largest gain occurs in Reference (+13.75 points, from 80.00\% to 93.75\%), where the robot must identify the object implicated by a past event and act on that same instance now. Imitation and Object Permanence also rise by 3.75 and 1.25 points (to 86.25\% and 95.00\%), while Counting maintains the baseline's 90.00\% accuracy (72/80). Across all 16 tasks, \method reaches 100\% on eight tasks and incurs zero per-task regressions (\cref{fig:results}a).

\subsection{What Makes Historical Evidence Actionable?}
\label{sec:ablation}

\paragraph{Component removals.}
We measure each component intervention on the TEST scenes where the removed module operates, using the corresponding intact configuration on those scenes as its matched control (\cref{tab:ablation}). Removing the event ledger or geometric refinement causes substantial drops of 45.00 and 30.00 points on repeated manipulation, while removing contact verification lowers success by 5.00 points. Across the 160 event-enhanced scenes, identity tracking contributes 1.88 points.

\begin{table}[!tb]
\centering
\small
\setlength{\tabcolsep}{3.4pt}
\caption{\textbf{Component ablations.} The headline row is the full 16-task TEST result (320 scenes). Other rows give matched success rates on the scenes affected by each intervention.}
\label{tab:ablation}
\vspace{-2mm}
\begin{tabular}{@{}lrrr@{}}
\toprule
\headrow
Condition & Scenes & Intact (\%) & Removed (\%)\\
\midrule
\oursrow
\method (overall) & 320 & \best{91.25} & --\\
\midrule
Event ledger & 20 & 100.00 & 55.00\\
Geometric refinement & 20 & 100.00 & 70.00\\
Contact verification & 20 & 100.00 & 95.00\\
Identity tracking & 160 & 94.38 & 92.50\\
JEV history plan & 160 & 94.38 & 87.50\\
Added goal tokens & 160 & 94.38 & 92.50\\
\bottomrule
\end{tabular}
\vspace{-3mm}
\end{table}

\paragraph{Historical plans and goal tokens.}
Withholding the VideoJev historical plan while retaining native video input lowers success by 6.88 points (94.38\% to 87.50\%) across the 160 affected scenes. Zeroing both added goal-token streams while keeping reconciled language stages and controller targets reduces success by 1.88 points, isolating the dual-stream token pathway.

\paragraph{From video answers to actions.}
On the 160 event-task scenes, plain action fine-tuning and JEV-conditioned training on the same dataset reach 86.88\% and 87.50\%, versus 86.88\% for the native policy (\cref{tab:stages}). Adding object binding with dual-stream tokens raises success to 88.75\%, and closing the loop with the ledger, contact verification, and refinement reaches 94.38\%. Whereas stages marked with $^\ast$ also expand phase coverage and corrective data, \cref{tab:ablation} isolates single-component removals on the final system. With the VideoRepick action module fixed, adding the ledger raises success from 11/20 to 13/20, and adding contact verification and refinement completes 20/20.

\begin{table}[!tb]
\centering
\small
\setlength{\tabcolsep}{5pt}
\caption{\textbf{From training signal to object-bound execution} on the eight event-enhanced tasks (160 TEST scenes). Rows marked $^\ast$ denote cumulative system stages.}
\label{tab:stages}
\vspace{-2mm}
\begin{tabular}{@{}lc@{}}
\toprule
\headrow
Stage & Success (\%)\\
\midrule
\smv (native) & 86.88\\
+ plain action training, same data & 86.88\\
+ JEV-conditioned action training & 87.50\\
+ object binding, dual-stream tokens$^\ast$ & 88.75\\
\oursrow
+ ledger, contact, refinement$^\ast$ & \best{94.38}\\
\bottomrule
\end{tabular}
\vspace{-3mm}
\end{table}

\subsection{Is the Evidence Itself Better?}
\label{sec:evidence}

\paragraph{Event-origin verification.}
On the independent VideoRepick VAL study (\cref{fig:results}b--c), physical event-origin verification raises candidate-event question accuracy from 102/120 (85.0\%) to 120/120 (100\%) and target selection from 17/20 to 20/20. Verification eliminates all 18 false affirmative answers while retaining all 20 true events.

\paragraph{Attribute memory and timing.}
Across the three cover tasks, binding the initially revealed color to its cover identity and tracking it through swaps improves historical-color accuracy from 148/232 (63.79\%) to 229/232 (98.71\%), lifting ButtonUnmaskSwap target selection from 17/20 to 20/20. For placement tasks, requiring verified release and pad persistence removes all false placement detections (2$\,\to\,$0 on VideoPlaceButton and 1$\,\to\,$0 on VideoPlaceOrder), while a local button check reduces mean button-timing error from 2.07\,s to 0.09\,s.

\paragraph{Execution-grounded progress.}
Across seven held-out TRAIN worlds, the event ledger counts all 29 complete grasp-release cycles without false positives or misses, reaching 0.949 precision and 0.890 recall on frame-level held states and linking verified progress to task completion.

\subsection{Qualitative Analysis}
\label{sec:qual}

\Cref{fig:teaser,fig:qual} illustrate representative TEST rollouts where native \smv fails and \method succeeds. In ButtonUnmaskSwap (\#15), cube colors are briefly exposed at $t=0.0\,\mathrm{s}$, covered at $t=1.6\,\mathrm{s}$, and exchanged across multiple swaps ($t=30.0\,\mathrm{s}$); the native policy loses object correspondence and uncovers an adjacent distractor, whereas \method propagates the observed red attribute along the cover's trajectory to uncover the correct target at $t=62.1\,\mathrm{s}$. In PickHighlight (\#11), after the transient visual highlight vanishes ($t=3.0\,\mathrm{s}$), \method retains the full set of highlighted tracks and coordinates visibility with the completion ledger to execute three distinct picks ($t=12.0, 20.0, 38.5\,\mathrm{s}$) without revisiting completed cubes. In VideoPlaceOrder (\#7) and VideoRepick (\cref{fig:teaser}a), temporal release verification identifies the demonstrated destination pad ($t=11.9\,\mathrm{s}$), while contact-verified cycle counting prevents empty or slipped grasps from prematurely advancing task stages.

\paragraph{Remaining failures.}
Residual errors stem primarily from low-level visuomotor precision rather than historical attribution. In VideoPlaceButton (85.0\%), event binding consistently selects the correct destination pad, and the remaining three failures arise during terminal alignment and release. Likewise, the lowest-scoring tasks---InsertPeg (50.0\%) and BinFill (75.0\%)---are bottlenecked by tight-clearance insertion and multi-object clutter.

\section{Discussion and Limitations}
\label{sec:discussion}

Our results show that video-level event judgments translate much more reliably into manipulation when the referenced object identity persists across action conditioning and execution. Consistent with this design, the largest gains appear in Reference (+13.75 points), where visually identical candidates are distinguished only by interaction history, alongside improvements in Imitation (+3.75 points) and Object Permanence (+1.25 points). On tasks not requiring instance-level historical disambiguation, such as Counting, behavior preservation maintains the base policy's 90.00\% accuracy without regression. Diagnostic studies confirm that Reference gains stem from eliminating false event attributions, tracking attributes through swaps, and verifying grasp-release cycles.

A current limitation is that our video-query interface uses structured prompt templates for recurring events, attributes, and temporal relations. Handling open-vocabulary instructions with unfamiliar predicates will require synthesizing candidate queries from natural language.

\begingroup
\widowpenalty=10000
\section{Conclusion}
\label{sec:conclusion}

We introduced \method, a closed-loop vision-language-action framework binding historical event evidence to object-specific robot actions. Frozen VideoJev hypotheses are grounded in current object identities via visual tracking and physical checks, guiding action generation through dual-stream goal conditioning and target-contrastive learning while geometric refinement and a contact-verified ledger preserve that identity across contact, release, and stage progression. Across all 16 tasks on the shared \robomme TEST subset (20 scenes per task), \method achieves 91.25\% overall success and 93.75\% on Reference, improving over \smv (86.56\%) by 4.69 percentage points.
\par
\endgroup

\section*{LLM Usage Statement}
ChatGPT was used to edit the manuscript and supplement for clarity, generate implementation code, check bibliography metadata and citation context, and update LaTeX tables and plots from supplied experimental counts. AI tools were also used to assist with the design and visual refinement of the architecture diagrams. It did not generate experimental rollouts or measurements. The rollout images are recorded experimental frames. The method uses the pretrained VideoJev model and the vision-language backbone of SimpleMemVLA as described in the paper.
{
    \small
    \bibliographystyle{ieeenat_fullname}
    \bibliography{main}

\begin{thebibliography}{29}
\providecommand{\natexlab}[1]{#1}
\providecommand{\url}[1]{\texttt{#1}}
\expandafter\ifx\csname urlstyle\endcsname\relax
  \providecommand{\doi}[1]{doi: #1}\else
  \providecommand{\doi}{doi: \begingroup \urlstyle{rm}\Url}\fi

\bibitem[Black et~al.(2025{\natexlab{a}})Black, Brown, Darpinian, Dhabalia,
  Driess, Esmail, Equi, Finn, Fusai, Galliker, Ghosh, Groom, Hausman, Ichter,
  Jakubczak, Jones, Ke, LeBlanc, Levine, Li-Bell, Mothukuri, Nair, Pertsch,
  Ren, Shi, Smith, Springenberg, Stachowicz, Tanner, Vuong, Walke, Walling,
  Wang, Yu, and Zhilinsky]{pi052025}
Kevin Black, Noah Brown, James Darpinian, Karan Dhabalia, Danny Driess, Adnan
  Esmail, Michael~Robert Equi, Chelsea Finn, Niccolo Fusai, Manuel~Y. Galliker,
  Dibya Ghosh, Lachy Groom, Karol Hausman, Brian Ichter, Szymon Jakubczak, Tim
  Jones, Liyiming Ke, Devin LeBlanc, Sergey Levine, Adrian Li-Bell, Mohith
  Mothukuri, Suraj Nair, Karl Pertsch, Allen~Z. Ren, Lucy~Xiaoyang Shi, Laura
  Smith, Jost~Tobias Springenberg, Kyle Stachowicz, James Tanner, Quan Vuong,
  Homer Walke, Anna Walling, Haohuan Wang, Lili Yu, and Ury Zhilinsky.
\newblock $\pi_{0.5}$: A vision-language-action model with open-world
  generalization.
\newblock In \emph{Proceedings of the 9th Conference on Robot Learning}, pages
  17--40. PMLR, 2025{\natexlab{a}}.

\bibitem[Black et~al.(2025{\natexlab{b}})Black, Brown, Driess, Esmail, Equi,
  Finn, Fusai, Groom, Hausman, Ichter, Jakubczak, Jones, Ke, Levine, Li-Bell,
  Mothukuri, Nair, Pertsch, Shi, Smith, Tanner, Vuong, Walling, Wang, and
  Zhilinsky]{pi02024}
Kevin Black, Noah Brown, Danny Driess, Adnan Esmail, Michael~Robert Equi,
  Chelsea Finn, Niccolo Fusai, Lachy Groom, Karol Hausman, Brian Ichter, Szymon
  Jakubczak, Tim Jones, Liyiming Ke, Sergey Levine, Adrian Li-Bell, Mohith
  Mothukuri, Suraj Nair, Karl Pertsch, Lucy~Xiaoyang Shi, Laura Smith, James
  Tanner, Quan Vuong, Anna Walling, Haohuan Wang, and Ury Zhilinsky.
\newblock $\pi_0$: A vision-language-action flow model for general robot
  control.
\newblock In \emph{Robotics: Science and Systems}, 2025{\natexlab{b}}.

\bibitem[Brohan et~al.(2023)Brohan, Brown, Carbajal, Chebotar, Dabis, Finn,
  Gopalakrishnan, Hausman, Herzog, Hsu, et~al.]{rt12023}
Anthony Brohan, Noah Brown, Justice Carbajal, Yevgen Chebotar, Joseph Dabis,
  Chelsea Finn, Keerthana Gopalakrishnan, Karol Hausman, Alex Herzog, Jasmine
  Hsu, et~al.
\newblock {RT-1}: Robotics transformer for real-world control at scale.
\newblock In \emph{Robotics: Science and Systems}, 2023.

\bibitem[Bulatov et~al.(2022)Bulatov, Kuratov, and Burtsev]{rmt2022}
Aydar Bulatov, Yury Kuratov, and Mikhail Burtsev.
\newblock Recurrent memory transformer.
\newblock In \emph{Advances in Neural Information Processing Systems}, pages
  11079--11091, 2022.

\bibitem[Cheng and Schwing(2022)]{xmem2022}
Ho~Kei Cheng and Alexander~G. Schwing.
\newblock {XMem}: Long-term video object segmentation with an atkinson-shiffrin
  memory model.
\newblock In \emph{European Conference on Computer Vision}, 2022.

\bibitem[Chi et~al.(2023)Chi, Feng, Du, Xu, Cousineau, Burchfiel, and
  Song]{diffusionpolicy2023}
Cheng Chi, Siyuan Feng, Yilun Du, Zhenjia Xu, Eric Cousineau, Benjamin
  Burchfiel, and Shuran Song.
\newblock Diffusion policy: Visuomotor policy learning via action diffusion.
\newblock In \emph{Robotics: Science and Systems}, 2023.

\bibitem[Dai et~al.(2026)Dai, Fu, Lee, Liu, Zhang, Yang, Finn, Fazeli, and
  Chai]{robomme2026}
Yinpei Dai, Hongze Fu, Jayjun Lee, Yuejiang Liu, Haoran Zhang, Jianing Yang,
  Chelsea Finn, Nima Fazeli, and Joyce Chai.
\newblock {RoboMME}: Benchmarking and understanding memory for robotic
  generalist policies.
\newblock In \emph{Proceedings of the 43rd International Conference on Machine
  Learning}, pages 22396--22450, 2026.

\bibitem[Fang et~al.(2025)Fang, Grotz, Pumacay, Wang, Fox, Krishna, and
  Duan]{sam2act2025}
Haoquan Fang, Markus Grotz, Wilbert Pumacay, Yi~Ru Wang, Dieter Fox, Ranjay
  Krishna, and Jiafei Duan.
\newblock {SAM2Act}: Integrating visual foundation model with a memory
  architecture for robotic manipulation.
\newblock In \emph{International Conference on Machine Learning}, pages
  15925--15942, 2025.

\bibitem[Ghosh et~al.(2024)Ghosh, Walke, Pertsch, Black, Mees, Dasari, Hejna,
  Kreiman, Xu, Luo, Tan, Chen, Vuong, Xiao, Sanketi, Sadigh, Finn, and
  Levine]{octo2024}
Dibya Ghosh, Homer~Rich Walke, Karl Pertsch, Kevin Black, Oier Mees, Sudeep
  Dasari, Joey Hejna, Tobias Kreiman, Charles Xu, Jianlan Luo, You~Liang Tan,
  Lawrence~Yunliang Chen, Quan Vuong, Ted Xiao, Pannag~R. Sanketi, Dorsa
  Sadigh, Chelsea Finn, and Sergey Levine.
\newblock Octo: An open-source generalist robot policy.
\newblock In \emph{Robotics: Science and Systems}, 2024.

\bibitem[Girdhar and Ramanan(2020)]{cater2020}
Rohit Girdhar and Deva Ramanan.
\newblock {CATER}: A diagnostic dataset for compositional actions and temporal
  reasoning.
\newblock In \emph{International Conference on Learning Representations}, 2020.

\bibitem[Hinton et~al.(2015)Hinton, Vinyals, and Dean]{hinton2015}
Geoffrey Hinton, Oriol Vinyals, and Jeff Dean.
\newblock Distilling the knowledge in a neural network.
\newblock \emph{arXiv preprint arXiv:1503.02531}, 2015.

\bibitem[Hu et~al.(2022)Hu, Shen, Wallis, Allen-Zhu, Li, Wang, Wang, and
  Chen]{lora2021}
Edward~J. Hu, Yelong Shen, Phillip Wallis, Zeyuan Allen-Zhu, Yuanzhi Li, Shean
  Wang, Lu Wang, and Weizhu Chen.
\newblock {LoRA}: Low-rank adaptation of large language models.
\newblock In \emph{International Conference on Learning Representations}, 2022.

\bibitem[Kim et~al.(2025)Kim, Pertsch, Karamcheti, Xiao, Balakrishna, Nair,
  Rafailov, Foster, Sanketi, Vuong, Kollar, Burchfiel, Tedrake, Sadigh, Levine,
  Liang, and Finn]{openvla2024}
Moo~Jin Kim, Karl Pertsch, Siddharth Karamcheti, Ted Xiao, Ashwin Balakrishna,
  Suraj Nair, Rafael Rafailov, Ethan~P. Foster, Pannag~R. Sanketi, Quan Vuong,
  Thomas Kollar, Benjamin Burchfiel, Russ Tedrake, Dorsa Sadigh, Sergey Levine,
  Percy Liang, and Chelsea Finn.
\newblock {OpenVLA}: An open-source vision-language-action model.
\newblock In \emph{Conference on Robot Learning}, pages 2679--2713, 2025.

\bibitem[Lee et~al.(2026)Lee, Jung, Cha, Lee, Wang, Choe, and
  Park]{beyondsce2026}
Hyunjoon Lee, Haebeom Jung, Eunsung Cha, Daeun Lee, Yu-Chiang~Frank Wang,
  Jaesung Choe, and Jaesik Park.
\newblock Beyond the current scene: Event-referential grasping with active view
  selection.
\newblock \emph{arXiv preprint arXiv:2609.39375}, 2026.

\bibitem[Li and Hoiem(2018)]{lwf2017}
Zhizhong Li and Derek Hoiem.
\newblock Learning without forgetting.
\newblock \emph{IEEE Transactions on Pattern Analysis and Machine
  Intelligence}, 40\penalty0 (12):\penalty0 2935--2947, 2018.

\bibitem[Lipman et~al.(2023)Lipman, Chen, Ben-Hamu, Nickel, and
  Le]{flowmatching2022}
Yaron Lipman, Ricky T.~Q. Chen, Heli Ben-Hamu, Maximilian Nickel, and Matt Le.
\newblock Flow matching for generative modeling.
\newblock In \emph{International Conference on Learning Representations}, 2023.

\bibitem[Liu et~al.(2023)Liu, Gong, and Liu]{rectifiedflow2023}
Xingchao Liu, Chengyue Gong, and Qiang Liu.
\newblock Flow straight and fast: Learning to generate and transfer data with
  rectified flow.
\newblock In \emph{International Conference on Learning Representations}, 2023.

\bibitem[Ravi et~al.(2025)Ravi, Gabeur, Hu, Hu, Ryali, Ma, Khedr, R{\"a}dle,
  Rolland, Gustafson, Mintun, Pan, Alwala, Carion, Wu, Girshick, Dollar, and
  Feichtenhofer]{sam22025}
Nikhila Ravi, Valentin Gabeur, Yuan-Ting Hu, Ronghang Hu, Chaitanya Ryali,
  Tengyu Ma, Haitham Khedr, Roman R{\"a}dle, Chloe Rolland, Laura Gustafson,
  Eric Mintun, Junting Pan, Kalyan~Vasudev Alwala, Nicolas Carion, Chao-Yuan
  Wu, Ross Girshick, Piotr Dollar, and Christoph Feichtenhofer.
\newblock {SAM} 2: Segment anything in images and videos.
\newblock In \emph{International Conference on Learning Representations}, 2025.

\bibitem[Ross et~al.(2011)Ross, Gordon, and Bagnell]{dagger2011}
St{\'e}phane Ross, Geoffrey Gordon, and Drew Bagnell.
\newblock A reduction of imitation learning and structured prediction to
  no-regret online learning.
\newblock In \emph{International Conference on Artificial Intelligence and
  Statistics}, pages 627--635, 2011.

\bibitem[Shi et~al.(2026)Shi, Xie, Liu, Sun, Liu, Wang, Zhou, Fan, Zhang, and
  Huang]{memoryvla2026}
Hao Shi, Bin Xie, Yingfei Liu, Lin Sun, Fengrong Liu, Tiancai Wang, Erjin Zhou,
  Haoqiang Fan, Xiangyu Zhang, and Gao Huang.
\newblock {MemoryVLA}: Perceptual-cognitive memory in vision-language-action
  models for robotic manipulation.
\newblock In \emph{International Conference on Learning Representations}, 2026.

\bibitem[Sridhar et~al.(2026)Sridhar, Pan, Sharma, and Finn]{memer2025}
Ajay Sridhar, Jennifer Pan, Satvik Sharma, and Chelsea Finn.
\newblock Scaling up memory for robotic control via experience retrieval.
\newblock In \emph{International Conference on Learning Representations}, 2026.

\bibitem[Sun et~al.(2025)Sun, Li, Dalal, Xu, Vikram, Zhang, Dubois, Chen, Wang,
  Koyejo, Hashimoto, and Guestrin]{ttt2024}
Yu Sun, Xinhao Li, Karan Dalal, Jiarui Xu, Arjun Vikram, Genghan Zhang, Yann
  Dubois, Xinlei Chen, Xiaolong Wang, Sanmi Koyejo, Tatsunori Hashimoto, and
  Carlos Guestrin.
\newblock Learning to (learn at test time): {RNNs} with expressive hidden
  states.
\newblock In \emph{International Conference on Machine Learning}, pages
  57503--57522, 2025.

\bibitem[Torne et~al.(2026)Torne, Pertsch, Walke, Vedder, Nair, Ichter, Ren,
  Wang, Tang, Stachowicz, Dhabalia, Equi, Vuong, Springenberg, Levine, Finn,
  and Driess]{mem2026}
Marcel Torne, Karl Pertsch, Homer Walke, Kyle Vedder, Suraj Nair, Brian Ichter,
  Allen~Z. Ren, Haohuan Wang, Jiaming Tang, Kyle Stachowicz, Karan Dhabalia,
  Michael Equi, Quan Vuong, Jost~Tobias Springenberg, Sergey Levine, Chelsea
  Finn, and Danny Driess.
\newblock {MEM}: Multi-scale embodied memory for vision language action models.
\newblock In \emph{Conference on Robot Learning}, 2026.

\bibitem[Van~Hoorick et~al.(2023)Van~Hoorick, Tokmakov, Stent, Li, and
  Vondrick]{vanhoorick2023}
Basile Van~Hoorick, Pavel Tokmakov, Simon Stent, Jie Li, and Carl Vondrick.
\newblock Tracking through containers and occluders in the wild.
\newblock In \emph{Proceedings of the IEEE/CVF Conference on Computer Vision
  and Pattern Recognition}, pages 13802--13812, 2023.

\bibitem[Yin et~al.(2026)Yin, Xu, Yang, Tam, Liu, Yao, Zeng, Cui, Wang, Yin,
  and Lin]{simplememvla2026}
Cheng Yin, Wang Xu, Junpeng Yang, Sikyuen Tam, Hanyu Liu, Yuan Yao, Xiangrui
  Zeng, Junbo Cui, Yequan Wang, Zhouping Yin, and Yankai Lin.
\newblock {SimpleMemVLA}: A simple but effective native-video memory for
  vision-language-action models.
\newblock \emph{arXiv preprint arXiv:2609.05533}, 2026.

\bibitem[Zawalski et~al.(2025)Zawalski, Chen, Pertsch, Mees, Finn, and
  Levine]{ecot2024}
Micha{\l} Zawalski, William Chen, Karl Pertsch, Oier Mees, Chelsea Finn, and
  Sergey Levine.
\newblock Robotic control via embodied chain-of-thought reasoning.
\newblock In \emph{Conference on Robot Learning}, pages 3157--3181, 2025.

\bibitem[Zhao et~al.(2025)Zhao, Lu, Kim, Fu, Zhang, Wu, Li, Ma, Han, Finn,
  Handa, Lin, Wetzstein, Liu, and Xiang]{cotvla2025}
Qingqing Zhao, Yao Lu, Moo~Jin Kim, Zipeng Fu, Zhuoyang Zhang, Yecheng Wu,
  Zhaoshuo Li, Qianli Ma, Song Han, Chelsea Finn, Ankur Handa, Tsung-Yi Lin,
  Gordon Wetzstein, Ming-Yu Liu, and Donglai Xiang.
\newblock {CoT-VLA}: Visual chain-of-thought reasoning for
  vision-language-action models.
\newblock In \emph{Proceedings of the IEEE/CVF Conference on Computer Vision
  and Pattern Recognition}, pages 1702--1713, 2025.

\bibitem[Zhu et~al.(2026)Zhu, Zeng, Si, Yang, Li, Qin, Zhou, Yao, Zhang, Qin,
  Zhang, Yang, Xu, Zhang, Guo, Wang, Duan, and Wang]{videojev2026}
Yuhan Zhu, Xiangyu Zeng, Qingyi Si, Chenxu Yang, Yifei Li, Luozheng Qin, Junhao
  Zhou, Dingyu Yao, Jun Zhang, Chuanyu Qin, Zhiqiu Zhang, Yuandong Yang, Yuqi
  Xu, Tianyu Zhang, Hongcheng Guo, Jiaqi Wang, Nan Duan, and Limin Wang.
\newblock {VideoJev}: System one model for video understanding and interaction.
\newblock \emph{arXiv preprint arXiv:2610.18615}, 2026.

\bibitem[Zitkovich et~al.(2023)Zitkovich, Yu, Xu, Xu, Xiao, Xia, Wu, Wohlhart,
  Welker, Wahid, et~al.]{rt22023}
Brianna Zitkovich, Tianhe Yu, Sichun Xu, Peng Xu, Ted Xiao, Fei Xia, Jialin Wu,
  Paul Wohlhart, Stefan Welker, Ayzaan Wahid, et~al.
\newblock {RT-2}: Vision-language-action models transfer web knowledge to
  robotic control.
\newblock In \emph{Conference on Robot Learning}, pages 2165--2183, 2023.

\end{thebibliography}
}
\clearpage
\appendix
\setcounter{figure}{0}
\setcounter{table}{0}
\setcounter{equation}{0}
\renewcommand{\thefigure}{S\arabic{figure}}
\renewcommand{\thetable}{S\arabic{table}}
\renewcommand{\theequation}{S\arabic{equation}}
\renewcommand{\theHfigure}{supp.\arabic{figure}}
\renewcommand{\theHtable}{supp.\arabic{table}}
\renewcommand{\theHequation}{supp.\arabic{equation}}
\section*{Supplementary Material}
This supplement provides observation, candidate-tracking, and 24-dimensional goal-encoding specifications (\cref{supp:obs}), training data, LoRA optimization, and task-specific component/checkpoint routing across all 16 \robomme tasks (\cref{supp:train}), closed-loop execution settings and complete ablation definitions (\cref{supp:exec}), per-task and evidence-level breakdowns (\cref{supp:results}), evaluation protocol and split provenance (\cref{supp:prov}), an explicit inventory separating online perceptual estimates from offline training supervision and geometric calibration (\cref{supp:information}), and real-world historical-target grasping experiments on a PiperX arm (\cref{supp:real-world}).

\section{Observations and Object Binding}
\label{supp:obs}

\paragraph{Input format and candidate extraction.}
We adopt the released \robomme~\cite{robomme2026} and \smv~\cite{simplememvla2026} observation interface.
At each decision step, the VLA backbone receives a front-camera video history sampled at 2\,fps over up to 60\,s, the current wrist-camera RGB frame, and an eight-dimensional proprioceptive vector.
The Franka Emika Panda arm is controlled at 20\,Hz, and the flow-matching action expert predicts chunks of 30 joint-and-gripper commands using 10 Euler integration steps from $\sigma{=}1$ to $\sigma{=}0$.
Current object candidates $\cO_t=\{o_t^i\}$ are segmented from the $256\!\times\!256$ front RGB image using calibrated color rules, connected-component analysis, and bright top-surface seed peaks that split adjacent or touching blocks.
Cross-frame candidate tracks $\cT_t^i$ use one-to-one bipartite matching based on color consistency, 2D centroid proximity, and motion continuity; unmatched tracks retain their last observed state and increment a missing-frame counter ($\mathrm{gap}$), while ambiguous multi-object collisions terminate the track segment rather than propagating uncertain identities.

\paragraph{Bidirectional VideoJev readers and task-family selection.}
Structured event queries to frozen VideoJev-4B~\cite{videojev2026} are instantiated from the public task instruction (\main{sec:binding}).
For ternary $\{\mathrm{Yes},\mathrm{No},\mathrm{Unknown}\}$ candidate queries, we evaluate both forward and reversed option orders, align their output probabilities by semantic label as in \maineq{eq:jev-order}, decode $\arg\max_c\bar p_i(c)$, and rank affirmative candidates by $\bar p_i(\mathrm{Yes})$.
Forward--reverse order agreement is logged and used by stricter stage-level checks, while $\mathrm{No}$ and $\mathrm{Unknown}$ remain distinct in reader diagnostics.
For five-way color queries in cover tasks, the same bidirectional probability alignment is applied across the five color choices, and the highest-scoring candidate is accepted when its decoded answer matches the requested color (\main{sec:binding}).

Across task families, upstream binding resolves current target $B_t$ as follows:
\begin{itemize}[leftmargin=*,itemsep=1pt,topsep=2pt]
\item \textbf{Multi-target highlight (\texttt{PickHighlight}):} All candidates satisfying $\arg\max_c\bar p_i(c)=\mathrm{Yes}$ enter the eligible target set $\cT$ (with cardinality inferred from history) ranked by $\bar p_i(\mathrm{Yes})$, and online selection chooses the next target using current stage color, visibility, and the uncompleted set. If object identity cannot be confirmed after a completed pick, execution falls back cleanly to the frozen native action path.
\item \textbf{Repeated actor reference (\texttt{VideoRepick}):} Physical interaction cues—lift onset, stable landing, and trajectory continuity—narrow selection when they uniquely verify an object supported by a $\mathrm{Yes}$ judgment; if physical cues are inconclusive, the semantic VideoJev judgment is retained.
\item \textbf{Attribute permanence through swaps (cover tasks):} Colors observed prior to occlusion are bound to their enclosing gray covers and propagated across subsequent cover exchanges.
\item \textbf{Temporal and button-referenced placement (\texttt{VideoPlaceButton}, \texttt{VideoPlaceOrder}):} Release timestamps, button-press intervals, pad tracks, and visible pad occupancy jointly resolve which destination pad satisfies the demonstrated temporal relation.
\end{itemize}

\paragraph{Association gates and reacquisition.}
In the online RGB tracker, cube and cover association uses a centroid distance gate of $12+\min(8,\mathrm{gap})$ pixels; after $\mathrm{gap}>8$ missing frames, reassociation additionally requires a nearest-neighbor margin of at least 4 pixels over the second-closest candidate.
Purple placement pads use an 8-pixel association gate.
Overlapping cover swaps are disambiguated by minimizing trajectory acceleration across candidate continuations, while pad swaps combine visible motion with completion cues and raise an unresolved flag if visual evidence remains ambiguous.
Occluded cubes and covers omit goal tokens rather than injecting stale coordinates, whereas a temporarily occluded pad may retain its last observed centroid as a stationary spatial memory estimate.
Following an inconclusive VideoJev read, the controller waits 64 environment steps before re-querying.

\paragraph{24-dimensional goal contract.}
\Cref{tab:supp-contract} defines every channel of the encoded goal vector $g_t=\Phi(B_t,\cO_t,s_t)\in\mathbb{R}^{24}$ (\main{sec:conditioning}) using zero-based indices.
Image coordinates originate at the top-left corner of the $256\!\times\!256$ front RGB frame ($x$ rightward, $y$ downward) and are normalized to $[-1,1]$.
Consistent with Secs.~\ref*{sec:binding} and~\ref*{sec:refinement} of the main paper, VideoJev scores govern target acceptance upstream rather than entering $g_t$ as raw scalars; whenever no eligible target is bound (or a target cube/cover is invisible), goal tokens $(Z_t^h,Z_t^e)$ are omitted from both conditioning streams and control falls back to the frozen native action head with the current stage text.

\begin{table}[ht]
\centering\footnotesize
\caption{\textbf{Specification of the 24-dimensional goal vector} $g_t$ for an accepted target $B_t$ (zero-based indices).}
\label{tab:supp-contract}
\setlength{\tabcolsep}{2.3pt}
\begin{tabularx}{\linewidth}{@{}l l >{\raggedright\arraybackslash}X@{}}
\toprule
\headrow
Index & Quantity & Encoding\\
\midrule
0--3 & Bounding box $(x_0,y_0,x_1,y_1)$ & $\text{pixel}/128-1$ in $[-1,1]$\\
4--5 & Region centroid $(x,y)$ & $\text{pixel}/128-1$ in $[-1,1]$\\
6 & Region area $A$ ($\text{px}^2$) & $\log(1+A)/7$\\
7--9 & Category (cube / cover / pad) & one-hot indicator\\
10--11 & Current centroid copy $(x,y)$ & $\text{pixel}/128-1$ in $[-1,1]$\\
12--13 & Reserved displacement slot & fixed to $0$\\
14--16 & Target acceptance indicator & $[1,0,0]$ for accepted $B_t$\\
17--18 & Reserved task / progress slot & fixed to $0$ before encoding\\
19 & Gripper opening width $w$ & $w/0.04$ ($w$ in meters)\\
20 & Reserved temporal slot & fixed to $0$ before encoding\\
21 & Goal-valid flag & $1$ for an accepted target\\
22 & Nearest distractor distance & centroid distance$/64$ (unclipped; $1$ if none)\\
23 & Identity-valid flag & $1$ when track association passes\\
\bottomrule
\end{tabularx}
\end{table}

\section{Training, Checkpoints, and Task Routing}
\label{supp:train}

\paragraph{Dataset construction and world-disjoint splits.}
All trainable \method parameters are optimized strictly on physically disjoint worlds drawn from the official \robomme TRAIN partition, reserving VAL for evidence diagnostics and holding TEST completely out until final evaluation (\cref{supp:prov}).
Across the eight object-event tasks, our base collection comprises 7,680 training samples from 160 TRAIN worlds and 384 checkpoint-selection samples from 32 disjoint TRAIN worlds.
Unambiguous RGB-to-expert target association (\cref{supp:information}) yields 3,600 training and 183 selection examples with qualified object bindings, and phase-balanced trajectory coverage expands the training set to 4,551 examples.
For \texttt{VideoRepick}, training mixes expert demonstrations and corrective data~\cite{dagger2011} in a 1:1 ratio, incorporating 192 expert-takeover segments initialized from real early-termination policy states; logged post-action observations are aligned to the subsequent expert command so that every takeover observation strictly precedes its target action chunk.

\paragraph{Dual-stream LoRA architecture and optimization.}
While VideoJev-4B~\cite{videojev2026}, the \smv vision--language backbone, and the base action DiT weights $W_0$ remain frozen, we train rank-$r{=}8$ LoRA~\cite{lora2021} adapters and two independent goal encoders from scratch (\maineq{eq:tokens}).
Each goal encoder ($f_h$ for the contextual hidden stream and $f_e$ for the token-embedding content stream) is an independent $\mathrm{Linear}(24,128)\!\to\!\mathrm{SiLU}\!\to\!\mathrm{Linear}(128,5120)$ MLP reshaped to $2\times 2560$, matching the VLM conditioning width before projection into the 2048-width, 16-block action DiT; the output layer of $f_e$ is zero-initialized.
Each encoder contributes $24\times 128 + 128 + 128\times 5120 + 5120 = 663{,}680$ parameters ($1{,}327{,}360$ across both encoders), and rank-8 updates $W_0x + U(Dx)$ (applied without extra $\alpha/r$ rescaling across conditioning, action, state, and flow-time input projections, QKV, attention-output, FFN, and adaLN projections in all 16 DiT blocks, and the final output projection) add $6{,}023{,}360$ parameters, totaling exactly $7{,}350{,}720$ ($7.35\text{M}$) trainable parameters per dual-stream action checkpoint (\main{sec:conditioning}).

We optimize \maineq{eq:learning} using AdamW with effective batch size 512, action-head learning rate $10^{-5}$, and goal-encoder learning rate $2\times 10^{-4}$ ($10^{-4}$ for integrated \texttt{VideoRepick}).
Flow time is sampled via $\sigma=u^{2/3}$ with $u\sim\mathcal U(0,1)$~\cite{flowmatching2022}.
Trajectory-tail padding is masked out; within the 30-step predicted chunk, the executed 16-step prefix receives loss weight $4.0$ and steps 17--30 receive weight $0.25$.
Native-behavior preservation~\cite{lwf2017} uses $\lambda_p=0.2$ across object-event tasks (and $0.2$ on expert samples / $0.05$ on corrective samples for \texttt{InsertPeg} recovery).
Target-contrastive ranking uses margin $\delta=5\times 10^{-4}$ for $\sigma\geq 0.5$, with $\lambda_r=0$ for balanced behavior cloning, $\lambda_r=0.5$ for standard ranking checkpoints, and $\lambda_r=0.25$ for integrated \texttt{VideoRepick}.
Within any task configuration, all candidate objects and language stages share one action checkpoint selected on physically disjoint held-out TRAIN worlds; the deployed \texttt{InsertPeg} multiscene recovery checkpoint and its step-320 phase-onset trigger (calibrated from TRAIN rollout phase-timing statistics) are likewise selected strictly on held-out TRAIN worlds prior to final TEST evaluation.

\paragraph{Task-specific component and checkpoint routing.}
Expanding \mainfig{fig:overview} and \main{sec:setup}, \cref{tab:supp-routing} summarizes how all 16 \robomme tasks route through \method's upstream readers, dual-stream action checkpoints, and closed-loop execution modules.
Tasks requiring historical object or pad disambiguation activate the eight-task object-event branch (160 TEST scenes), \texttt{InsertPeg} uses its dedicated phase-triggered multiscene recovery checkpoint (\cref{tab:supp-controls}), and the remaining seven Counting and Imitation tasks execute through the preserved native \smv pathway with goal tokens omitted, guaranteeing zero interference on non-referential skills.

\section{Execution Settings and Ablation Controls}
\label{supp:exec}

\paragraph{Causal GRU event estimator.}
For repeated manipulation (\main{sec:ledger}), a lightweight causal network maps 119-dimensional per-sample RGB and proprioceptive features through $\mathrm{Linear}(119,64)\!\to\!\mathrm{SiLU}\!\to\!\mathrm{GRU}(64,48)\!\to\!\mathrm{Linear}(48,3)$ ($7{,}680+16{,}416+147=24{,}243$ parameters) to classify the object state into \{\emph{table}, \emph{held}, \emph{other}\}.
Input features combine target visibility, relative 2D position and velocity, region scale, joint and gripper deltas, local front-camera color/motion descriptors, and wrist-camera color statistics, standardized by TRAIN means and standard deviations (floored at $0.03$).
A sliding 32-sample window (left-padded with zeros) is re-encoded every two environment steps from a zero initial hidden state.

Offline state labels on TRAIN define \emph{held} when the object is grasped above $0.05$\,m, \emph{table} when ungrasped below $0.045$\,m, and \emph{other} otherwise.
We train on 441 object sequences from 28 TRAIN worlds and select checkpoints on 87 sequences from 7 physically disjoint TRAIN worlds using class-balanced batches ($16$ windows per class), AdamW (learning rate $5\times 10^{-4}$, weight decay $0.01$, gradient clip $1.0$), and cross-entropy on the final step over 800 updates (evaluating steps 200, 400, and 800; deploying step 200 with held probability threshold $0.7$).
On the 7 held-out TRAIN worlds, this estimator + ledger pipeline detects $29/29$ complete grasp-release cycles with zero false positives or misses, achieving $0.949$ precision and $0.890$ recall on frame-level \emph{held} classification (\main{sec:evidence}).

\paragraph{Stage reconciliation, contact verification, and refinement.}
At episode reset, the feature window, track table, and object ledger $m_t$ initialize empty.
At each decision step (\maineq{eq:ledger}), the backbone generates a native language stage; if $m_t$ overrides that stage (e.g., enforcing another pick when verified cycles remain, or permitting completion only once the target count is reached), the reconciled stage text replaces the generated text in the input token sequence before the single standard conditioning pass recomputes $(C_t^h,C_t^e)$ and appends $(Z_t^h,Z_t^e)$, incurring no second autoregressive decoding pass.
Even when execution falls back to the native head, it still receives the ledger-reconciled stage text.

Contact verification (\main{sec:ledger}) requires concordant target-local contact cues (TCP--target proximity and wrist-camera appearance), a sustained non-empty gripper width ($0.008$--$0.03$\,m), and a kinematic lift exceeding $0.06$\,m above the calibrated table plane.
Cycle completion requires placement evidence followed by three consecutive gripper-opening observations, which increments $n^i$ and clears prior contact flags while retaining the observation window.
Nominal control executes 16-step action prefixes; when object-constrained geometric refinement $\Gamma$ (\maineq{eq:execution}) is triggered, the controller re-observes every 4 commands for at most 160 total steps and up to two visibility-restoring retries after an empty grasp.

\begin{table}[t]
\centering\small
\setlength{\tabcolsep}{2.9pt}
\caption{\textbf{Per-task breakdown of VideoJev plan and goal-token ablations} across the eight object-event tasks (20 TEST scenes per task, 160 scenes total), corresponding to \maintab{tab:ablation}.}
\label{tab:supp-jev}
\begin{tabular}{@{}lccc@{}}
\toprule
\headrow
Task & Intact & Plan off & Tokens off\\
\midrule
VideoUnmask & 20 & 20 & 20\\
ButtonUnmask & 20 & 20 & 20\\
VideoUnmaskSwap & 17 & 17 & 16\\
ButtonUnmaskSwap & 19 & 18 & 18\\
PickHighlight & 20 & 19 & 20\\
VideoRepick & 20 & 11 & 20\\
VideoPlaceButton & 17 & 17 & 17\\
VideoPlaceOrder & 18 & 18 & 17\\
\midrule
\oursrow
Event tasks (/160) & \best{151} & 140 & 148\\
Affected scenes (\%) & \best{94.38} & 87.50 & 92.50\\
\bottomrule
\end{tabular}
\end{table}

\paragraph{Complete definitions of ablation controls.}
Each single-component removal in \maintab{tab:ablation} (\main{sec:ablation}) disables exactly one mechanism while holding checkpoints and remaining modules fixed on the affected scenes:
\begin{itemize}[leftmargin=*,itemsep=1pt,topsep=2pt]
\item \textbf{JEV history plan (\emph{Plan off}, 160 scenes; \cref{tab:supp-jev}):} Withholds upstream VideoJev historical event scoring while keeping native timestamped video input to \smv; placement targets rely solely on current-frame RGB detections ($151/160\to 140/160$, $-6.88$~pp).
\item \textbf{Added goal tokens (\emph{Tokens off}, 160 scenes; \cref{tab:supp-jev}):} Zeros $(Z_t^h,Z_t^e)$ in both streams while retaining reconciled stage text and controller-level targets ($151/160\to 148/160$, $-1.88$~pp).
\item \textbf{Identity tracking (160 scenes):} Disables cross-frame RGB track association and swap-state propagation so binding relies only on single-frame detections ($151/160\to 148/160$, $-1.88$~pp).
\item \textbf{Event ledger, Geometric refinement, and Contact verification (20 \texttt{VideoRepick} scenes):} Respectively disables ledger-driven cycle counting and stage reconciliation ($20/20\to 11/20$, $-45.00$~pp), bypasses bounded geometric correction $\Gamma$ ($20/20\to 14/20$, $-30.00$~pp), or removes multi-cue contact verification prior to holding updates ($20/20\to 19/20$, $-5.00$~pp).
\end{itemize}
Additionally, disabling bright-top seed splitting on \texttt{VideoRepick} leaves performance unchanged at $20/20$ ($100.0\%$), as trajectory continuity and physical origin checks suffice across those scenes.
For \texttt{InsertPeg}, \cref{tab:supp-controls} reports post-freeze factorized mechanism ablations alongside our deployed \emph{Multiscene recovery} configuration ($10/20$, $50.0\%$).
During initial exploration on TRAIN and a small 8-scene VAL probe, single-cohort factorized settings tied at $4/8$ on VAL (\cref{tab:supp-controls}), motivating broader corrective collection across multiple TRAIN worlds and checkpoint/trigger selection (activating recovery after step 320 under compatible grasp and insertion-phase cues) strictly on physically disjoint held-out TRAIN worlds—hence no separate 8-scene VAL run (``--'') was logged for the final multiscene checkpoint.
After freezing that deployed configuration for the 320-scene TEST evaluation, the five factorized single-cohort baselines were evaluated once on the same 20 TEST scenes solely as controlled ablations isolating phase gating, single-cohort weights, blending strength, and prefix length ($16$ vs.\ $4$ steps), with zero TEST feedback into model or threshold selection.

\begin{table}[t]
\centering\small
\caption{\textbf{\texttt{InsertPeg} recovery ablations.} The top five rows form a post-freeze controlled comparison isolating trigger, blending, and prefix choices across the 20 TEST and 8 VAL scenes; the bottom row gives the TRAIN-selected multiscene recovery checkpoint deployed in the headline evaluation (``--'' indicates that checkpoint selection used held-out TRAIN worlds rather than the 8-scene VAL probe).}
\label{tab:supp-controls}
\begin{tabular}{@{}lcc@{}}
\toprule
\headrow
Variant & TEST (/20) & VAL (/8)\\
\midrule
Native \smv & 7 & 4\\
Phase trigger only & 8 & 4\\
Learned checkpoint only & 7 & 4\\
Half-strength blend, 16-step prefix & 9 & 4\\
Half-strength blend, 4-step prefix & 7 & 4\\
\midrule
\oursrow
Multiscene recovery (deployed) & \best{10} & --\\
\bottomrule
\end{tabular}
\end{table}

\section{Per-Task and Evidence-Level Results}
\label{supp:results}

\Cref{tab:supp-tasks} reports the complete 16-task scene-paired success breakdown of \smv and \method on the shared 320-scene TEST subset underlying \maintab{tab:main} and Fig.~\ref*{fig:results}a of the main paper (\cref{supp:prov} details multi-seed baseline averaging vs.\ deterministic scene-paired evaluation).
Summing per-task successes (20 scenes per task, 80 per four-task category) yields the exact category rates reported in \main{sec:main}: Counting $72/80$ ($90.00\%$ vs.\ $72/80=90.00\%$), Object Permanence $76/80$ ($95.00\%$ vs.\ $75/80=93.75\%$, $+1.25$~pp), Reference $75/80$ ($93.75\%$ vs.\ $64/80=80.00\%$, $+13.75$~pp), Imitation $69/80$ ($86.25\%$ vs.\ $66/80=82.50\%$, $+3.75$~pp), and Overall $292/320$ ($91.25\%$ vs.\ $277/320=86.56\%$, $+4.69$~pp; note that \maintab{tab:main} rounds compact columns to one decimal place where required by layout).
\method achieves $100.0\%$ on 8 of 16 tasks and exhibits zero per-task regressions relative to \smv.

\begin{table}[t]
\centering\small
\caption{\textbf{Per-task success rates (\%)} on the shared official TEST subset (20 scenes per task, 320 scenes total).}
\label{tab:supp-tasks}
\vspace{-2mm}
\setlength{\tabcolsep}{4.5pt}
\begin{tabular}{@{}lrr@{}}
\toprule
\headrow
Task & \smv (\%) & \method (\%)\\
\midrule
\secrow{3}{Counting}
BinFill & 75.0 & 75.0\\
PickXtimes & 100.0 & 100.0\\
SwingXtimes & 100.0 & 100.0\\
StopCube & 85.0 & 85.0\\
\midrule
\secrow{3}{Object Permanence}
VideoUnmask & 100.0 & 100.0\\
ButtonUnmask & 100.0 & 100.0\\
VideoUnmaskSwap & 85.0 & 85.0\\
ButtonUnmaskSwap & 90.0 & \best{95.0}\\
\midrule
\secrow{3}{Reference}
PickHighlight & 95.0 & \best{100.0}\\
VideoRepick & 55.0 & \best{100.0}\\
VideoPlaceButton & 85.0 & 85.0\\
VideoPlaceOrder & 85.0 & \best{90.0}\\
\midrule
\secrow{3}{Imitation}
MoveCube & 100.0 & 100.0\\
InsertPeg & 35.0 & \best{50.0}\\
PatternLock & 100.0 & 100.0\\
RouteStick & 95.0 & 95.0\\
\midrule
\oursrow
All 16 tasks (mean) & 86.56 & \best{91.25}\\
\bottomrule
\end{tabular}
\end{table}

\Cref{tab:supp-evidence} details the evidence-level diagnostics summarized in \main{sec:evidence} and Fig.~\ref*{fig:results}b--c of the main paper, comparing raw frozen VideoJev-4B outputs (\emph{Before}) against physically verified and track-propagated judgments (\emph{After}).
In \texttt{VideoRepick} (20 independent official VAL scenes, 120 candidate-event queries), physical origin verification eliminates all 18 false affirmative answers while preserving $20/20$ true events ($102/120\to 120/120$).
Across the three color-queried cover tasks (\texttt{VideoUnmask}, \texttt{ButtonUnmask}, and \texttt{ButtonUnmaskSwap}), pooling historical-color queries yields $(55+52+41)/(83+79+70)=148/232$ ($63.79\%$) before tracking and $(83+78+68)/232=229/232$ ($98.71\%$) after swap-aware propagation, while scene-level target selection reaches $20/20$ on both \texttt{ButtonUnmaskSwap} and \texttt{VideoUnmaskSwap}.
On placement and button-timing cohorts, visible occupancy and local button verification remove all false placement attributions and cut mean button-time error from $2.07$\,s to $0.09$\,s.

\begin{table}[t]
\centering\small
\caption{\textbf{Evidence-level verification diagnostics} using the same frozen VideoJev-4B judge before and after physical/track verification. Cohorts: 20 official VAL scenes for \texttt{VideoRepick}; 20 TEST scenes per task for cover and placement tasks; 20 auxiliary scenes for button timing.}
\label{tab:supp-evidence}
\vspace{-2mm}
\setlength{\tabcolsep}{3.5pt}
\begin{tabular}{@{}llcc@{}}
\toprule
\headrow
Task & Measurement & Before & After\\
\midrule
\secrow{4}{Event-origin verification}
VideoRepick & question accuracy & 102/120 & \best{120/120}\\
VideoRepick & target selection & 17/20 & \best{20/20}\\
VideoRepick & false Yes (count $\downarrow$) & 18 & \best{0}\\
VideoRepick & true events retained & 20/20 & 20/20\\
\midrule
\secrow{4}{Attribute memory through swaps}
VideoUnmask & historical color & 55/83 & \best{83/83}\\
ButtonUnmask & historical color & 52/79 & \best{78/79}\\
ButtonUnmaskSwap & historical color & 41/70 & \best{68/70}\\
ButtonUnmaskSwap & target selection & 17/20 & \best{20/20}\\
VideoUnmaskSwap & target selection & 18/20 & \best{20/20}\\
\midrule
\secrow{4}{Placement and timing}
VideoPlaceButton & false placements $\downarrow$ & 2 & \best{0}\\
VideoPlaceOrder & false placements $\downarrow$ & 1 & \best{0}\\
Button scenes & within 1\,s & 16/20 & \best{20/20}\\
Button scenes & mean error (s) $\downarrow$ & 2.07 & \best{0.09}\\
\bottomrule
\end{tabular}
\end{table}

\section{Evaluation and Data Provenance}
\label{supp:prov}

Following \robomme~\cite{robomme2026} and \smv~\cite{simplememvla2026}, we evaluate the first 20 scenes in index order (indices 0--19) of each task's official TEST split, forming a fixed 320-scene benchmark (80 scenes per four-task category) shared across all compared methods in \maintab{tab:main} and Fig.~\ref*{fig:teaser}c of the main paper.
The TEST split is strictly held out from prompt design, calibration, hyperparameter tuning, and checkpoint selection, all of which are finalized on physically disjoint TRAIN worlds before TEST rollouts begin.

In \maintab{tab:main}, prior baseline rows follow the stochastic multi-run evaluation protocol of~\cite{simplememvla2026} on this 320-scene subset: because flow-matching and stochastic memory policies inject random initial Gaussian noise and run-to-run sampling/training variance, reference baselines report mean success rates averaged across multiple independent evaluation/training runs (seeds) over the 20 TEST scenes per task—naturally yielding continuous one-decimal category averages (e.g., $17.0\%$, $29.1\%$, $31.5\%$, $20.6\%$) rather than single-trial $1/80$ ($1.25\%$) increments, while remaining closely aligned with the broader-split trends reported in~\cite{robomme2026,simplememvla2026}.
For our direct head-to-head comparison and fine-grained behavioral attribution between released \smv and \method, both policies are evaluated under deterministic 1-to-1 scene-paired seeds on identical raw observation streams across all 320 TEST scenes and scored by the official terminal environment predicate ($277/320=86.56\%$ vs.\ $292/320=91.25\%$).
Locking one matched seed configuration per scene enables exact scene-level win/loss pairing (\mainfig{fig:qual}), strict zero-regression verification (\cref{tab:supp-tasks}), and matched-scene single-component ablations (\maintab{tab:ablation}, \cref{tab:supp-jev}).
Separate non-TEST cohorts prevent any evaluation leakage: \texttt{VideoRepick} question/selection diagnostics use 20 official VAL scenes, button-timing error uses 20 auxiliary scenes, and causal GRU cycle validation uses 7 held-out TRAIN worlds.
Qualitative visualizations in Figs.~\ref*{fig:teaser} and~\ref*{fig:qual} of the main paper depict recorded front-camera TEST frames overlaid with online estimated bindings.

\onecolumn
\section{Information Sources and Task-Level Routing}
\label{supp:information}

\paragraph{Scope of the information inventory.}
\Cref{tab:supp-information} audits every intermediate variable in \method's eight-task object-event branch, explicitly separating online RGB/proprioceptive estimates from offline TRAIN supervision and static camera--plane calibration.
At test time, both \smv and \method receive the exact same RGB history, wrist observations, proprioception, and task instruction; no simulator object poses, ground-truth actor IDs, scripted swap permutations, or contact/completion flags are accessed during policy execution.

\begin{center}
\begin{minipage}{\textwidth}
\captionsetup{hypcap=false}
\centering
\footnotesize
\setlength{\tabcolsep}{3.5pt}
\renewcommand{\arraystretch}{1.10}
\captionof{table}{\textbf{Information sources for object-event augmentation.}
Online perceptual estimates, offline privileged training supervision, and static TRAIN calibration are separated explicitly.
GT denotes simulator or expert ground truth.}
\label{tab:supp-information}
\begin{tabularx}{\textwidth}{@{}>{\raggedright\arraybackslash}p{0.13\textwidth}>{\raggedright\arraybackslash}p{0.275\textwidth}>{\raggedright\arraybackslash}p{0.20\textwidth}>{\raggedright\arraybackslash}p{0.19\textwidth}>{\raggedright\arraybackslash}X@{}}
\toprule
\headrow
Variable & Online construction & Offline TRAIN / calibration GT & Online privileged state & \smv baseline input\\
\midrule
Current candidates & RGB color thresholds, connected components, bright-top seeds, and cube/cover/pad segmentation rules. & Candidate extraction uses no GT list; expert pixels supervise training association. & No simulator candidate list is read. & Same RGB; no explicit candidate list.\\
History tracks & Centroid, color, and motion continuity; trajectory-acceleration disambiguation on overlapping cover swaps. & RGB generates tracks; GT identity associations are used only for offline supervision and diagnostic scoring. & No simulator actor ID or scripted swap order is read. & Historical video; no explicit object tracks.\\
Image geometry & Bounding boxes, centroids, and log areas computed from segmented RGB regions (\cref{tab:supp-contract}). & No geometric GT labels are required to form $g_t$. & No true 2D/3D object pose is read. & RGB; no explicit geometric goal vector.\\
Table coordinates and TCP & Fixed pixel--plane homography/mapping, Panda URDF/base kinematics, and joint forward kinematics. & TRAIN object positions and grasp states calibrate the static pixel--plane mapping, tool offset, and table height. & Fixed calibration + live joint angles; no live GT object pose. & Proprioception; no calibrated spatial correction.\\
Category & Cube, cover, or pad assigned from known task family and RGB appearance rules. & Known task/category priors (not open-vocabulary object recognition). & No simulator actor category is read. & Task instruction; no category one-hot.\\
Validity / identity flags & Populated when a candidate passes upstream event acceptance, visibility, and track-gate checks. & Offline pipeline filters out ambiguous target associations during training-set preparation. & No GT identity-correctness flag is read; bits are rule indicators, not calibrated probabilities. & No equivalent validity indicators.\\
Target-local contact & TCP--target proximity, low height, sustained gripper width, closing commands, kinematic lift, and wrist RGB color. & TRAIN trajectories calibrate thresholds and supervise the causal GRU state estimator. & No simulator contact or grasp boolean is read. & RGB + proprioception; no contact verifier.\\
Holding / release / cycles & Causal GRU predictions combined with multi-cue contact and release checks update ledger $m_t$. & TRAIN grasp flags and object heights provide offline 3-way state labels (\cref{supp:exec}). & Estimated purely from online observations and commands; no GT cycle count is read. & Native video/subtask; no explicit object ledger.\\
Cover identity / hidden color & Gray-cover segmentation and motion tracking propagate pre-occlusion cube colors across swaps. & Expert target coordinates supervise action training; visual tracking uses RGB only. & No internal cube color, cover ID, or swap script is read. & Same video history; no explicit attribute propagation.\\
Pad location / identity & Purple-pad detection and RGB motion/occupancy evidence maintain pad positions and swap status. & Expert placement coordinates supervise action training. & No GT pad pose or scripted swap state is read. & RGB; no explicit pad identity memory.\\
Task metadata & Public task identifier selects reader template and checkpoint (\cref{tab:supp-routing}); instruction supplies color, count, and order. & Official task and grounded-subtask annotations organize offline training splits. & Public task and instruction only; scene/seed IDs serve evaluation logging only. & Same public task and instruction.\\
\bottomrule
\end{tabularx}
\captionsetup{hypcap=true}
\end{minipage}
\end{center}

\begin{center}
\begin{minipage}{\textwidth}
\captionsetup{hypcap=false}
\centering
\footnotesize
\setlength{\tabcolsep}{3.8pt}
\renewcommand{\arraystretch}{1.12}
\captionof{table}{\textbf{Task-specific component routes and checkpoint configurations across all 16 \robomme tasks} (expanding \mainfig{fig:overview} and \main{sec:setup}).
All 16 tasks share the same frozen VideoJev-4B judge and frozen \smv VLM/action base weights.}
\label{tab:supp-routing}
\begin{tabularx}{\textwidth}{@{}>{\raggedright\arraybackslash}p{0.19\textwidth}>{\raggedright\arraybackslash}p{0.23\textwidth}>{\raggedright\arraybackslash}p{0.21\textwidth}>{\raggedright\arraybackslash}p{0.17\textwidth}X@{}}
\toprule
\headrow
Task family (scenes) & Tasks & Upstream evidence \& tracking & Action checkpoint \& stream conditioning & Closed-loop execution \& fallback\\
\midrule
Object Permanence: covers (80 TEST) & \texttt{VideoUnmask}, \texttt{ButtonUnmask}, \texttt{VideoUnmaskSwap}, \texttt{ButtonUnmaskSwap} & Bidirectional 5-color VideoJev query + RGB cover tracking \& swap attribute propagation. & Task-selected dual-stream LoRA + $2\times 2$ goal tokens ($\lambda_p{=}0.2$, $\lambda_r\in\{0,0.5\}$). & 16-step prefixes; omits goal tokens if target cover is unavailable.\\
Reference: multi-target highlight (20 TEST) & \texttt{PickHighlight} & Bidirectional Yes/No/Unknown VideoJev query + multi-object set $\cT$, visibility, and unfinished filter. & Task-selected dual-stream LoRA + $2\times 2$ goal tokens ($\lambda_p{=}0.2$, $\lambda_r\in\{0,0.5\}$). & 16-step prefixes; returns to frozen native path if post-pick identity is unconfirmed.\\
Reference: repeated actor (20 TEST) & \texttt{VideoRepick} & Bidirectional Yes/No/Unknown VideoJev query + physical lift/landing origin verification + RGB tracking. & Integrated \texttt{VideoRepick} dual-stream LoRA + $2\times 2$ goal tokens ($\lambda_p{=}0.2$, $\lambda_r{=}0.25$, encoder LR $10^{-4}$, 192 takeovers). & Causal GRU + contact-verified object ledger $m_t$ + stage reconciliation + 4-step geometric refinement $\Gamma$.\\
Reference: temporal / button placement (40 TEST) & \texttt{VideoPlaceButton}, \texttt{VideoPlaceOrder} & Bidirectional VideoJev temporal/button/release scoring + pad tracking \& visible occupancy checks. & Task-selected dual-stream LoRA + $2\times 2$ pad goal tokens ($\lambda_p{=}0.2$, $\lambda_r\in\{0,0.5\}$). & 16-step prefixes; tracked pads may retain last observed centroid across brief occlusion.\\
Imitation: tight-clearance insertion (20 TEST) & \texttt{InsertPeg} & No object-event query; TRAIN-calibrated phase-compatibility monitor after step 320. & TRAIN-selected multiscene recovery LoRA checkpoint ($\lambda_p{=}0.2$ expert, $0.05$ corrective; \cref{tab:supp-controls}). & Phase-eligible recovery execution.\\
Counting \& remaining Imitation (140 TEST) & \texttt{BinFill}, \texttt{PickXtimes}, \texttt{SwingXtimes}, \texttt{StopCube}, \texttt{MoveCube}, \texttt{PatternLock}, \texttt{RouteStick} & Native \smv 2\,fps timestamped video history and subtask generation only. & Goal tokens omitted; frozen native \smv action DiT ($v_0$). & Standard 16-step native execution, preserving baseline skills without regression.\\
\bottomrule
\end{tabularx}
\captionsetup{hypcap=true}
\end{minipage}
\end{center}

\twocolumn
\subsection{Offline Supervision, Calibration, and Evaluation Reset}

\paragraph{Expert grounded-target association during training.}
Offline training targets are not pseudo-labeled by VideoJev alone.
Instead, the training-data pipeline reads pixel coordinates from the official \robomme grounded-subtask annotations and matches them to the nearest unambiguous RGB candidate segmented in that frame.
Thus, candidate bounding boxes and centroids always come from the RGB detector (\cref{tab:supp-contract}), while expert coordinate annotations supervise which RGB candidate corresponds to $g^+$ (and which remaining visible candidates supply real scene alternatives $g^-$ in \maineq{eq:learning}).
Frames with missing or ambiguous candidate associations are excluded from goal-token supervision.

\paragraph{Robot kinematics versus TRAIN-calibrated plane mapping.}
The Panda URDF, joint limits, and fixed robot-base transform are standard robot hardware specifications.
Separately, the static pixel-to-table mapping, end-effector tool offset, and table plane height are calibrated once using object positions and grasp states from the TRAIN split.
At test time, geometric refinement $\Gamma$ (\maineq{eq:execution}) combines this fixed calibration with live joint forward kinematics and RGB target centroids, without reading true simulator object poses.
Similarly, the causal GRU state estimator uses TRAIN simulator grasp flags and heights solely to construct offline cross-entropy labels (\cref{supp:exec}).

\paragraph{Interpretation of goal-validity indicators.}
Channels 21 and 23 of $g_t$ (\cref{tab:supp-contract}) record whether a candidate satisfied the deterministic upstream acceptance, visibility, and track-association gates.
They function as structured interface indicators for the goal encoders rather than calibrated posterior probabilities of semantic correctness or grasp success.
Likewise, cube/cover/pad indicators reflect known task-family appearance rules rather than open-vocabulary category discovery.

\paragraph{Environment reset verification.}
In \texttt{VideoRepick}, episodes begin with a scripted demonstration phase before control is handed to the evaluated policy.
During environment \texttt{reset()}, our evaluation wrapper checks the simulator's internal stage index solely to verify that the scripted demonstration finished cleanly and reached the initial agent-execution stage (retrying reset up to three times if initialization stalls).
This simulator field is never read after \texttt{reset()} returns and is never exposed to \method or any baseline policy.

\onecolumn
\section{Real-World Historical-Target Grasping}
\label{supp:real-world}

\paragraph{Task and setup.}
We evaluate \method on a real-world historical-reference task using a PiperX robotic arm.
A human first lifts one of the wooden blocks, returns it to the table, and reshuffles the blocks before the robot acts.
The robot must then grasp the same block that the human initially lifted.
We fine-tune the real-world policy on 40 demonstrations and evaluate on the remaining 10 held-out episodes.
VideoJev judges the current candidates against the recorded human interaction, and \method binds the demonstrated target to the corresponding block for grasp execution.

\paragraph{Results.}
VideoJev correctly judges every candidate across all 10 test episodes, achieving 100\% candidate-level judgment accuracy.
\method identifies the demonstrated target and successfully grasps it in all 10 episodes (\cref{tab:supp-real-world}).
On the same task, $\pi_{0.5}$~\cite{pi052025} achieves 30\% success (3/10), while \method reaches 100\% (10/10), an improvement of 70 percentage points.
These results demonstrate effective historical-event binding and grasp execution on physical hardware.
\Cref{fig:supp-real-world} follows the demonstrated block through reshuffling to the successful robot lift in three recorded episodes.

\begin{center}
\begin{minipage}{0.74\textwidth}
\captionsetup{hypcap=false}
\centering\small
\captionof{table}{\textbf{Real-world grasping success on the 10 held-out episodes.}}
\label{tab:supp-real-world}
\setlength{\tabcolsep}{14pt}
\begin{tabular}{@{}lcc@{}}
\toprule
\headrow
Method & Successful episodes & Success rate (\%)\\
\midrule
$\pi_{0.5}$ & 3/10 & 30.0\\
\oursrow
\method & \best{10/10} & \best{100.0}\\
\bottomrule
\end{tabular}
\end{minipage}
\end{center}

\begin{center}
\begin{minipage}{\textwidth}
\captionsetup{hypcap=false}
\centering
\includegraphics[width=0.96\linewidth]{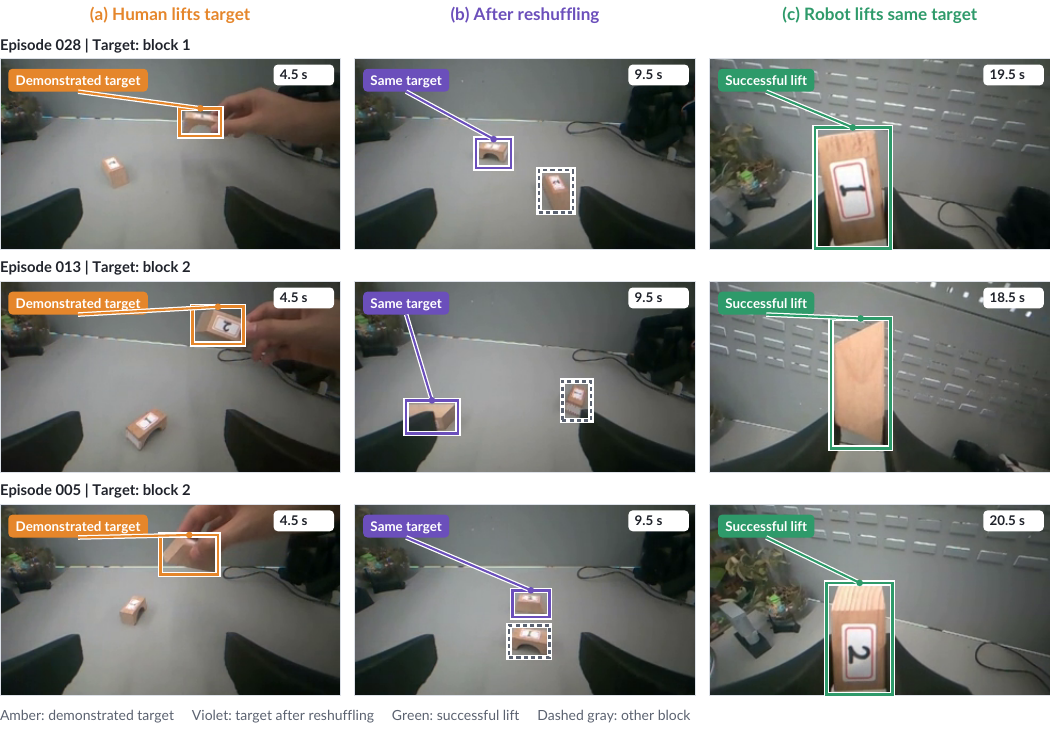}
\captionof{figure}{\textbf{Real-world historical-target grasping with a PiperX arm.}
Each row shows one recorded episode: (a) the human lifts the target block, (b) the blocks are reshuffled, and (c) the robot grasps and lifts the same target.
Added annotations mark the demonstrated target in amber, its corresponding instance after reshuffling in violet, and the successful lift in green; dashed gray boxes mark the other block.
Time stamps are seconds from the start of each source video.
The three examples show successful target recovery across different block identities and rearrangements.}
\label{fig:supp-real-world}
\end{minipage}
\end{center}
\twocolumn

\end{document}